\documentclass[10pt,twocolumn,letterpaper]{article}

\usepackage[pagenumbers]{cvpr} %

\usepackage[table]{xcolor}         %

\usepackage{booktabs}
\usepackage{graphicx}
\usepackage{multirow}
\usepackage{verbatim}

\definecolor{refgray}{gray}{0.55}  %
\definecolor{oursbg}{RGB}{232,243,255}

\newcolumntype{+}{>{\global\let\currentrowstyle\relax}}
\newcolumntype{^}{>{\currentrowstyle}}

\usepackage{tikz}
\definecolor{teaserbg}{HTML}{ECEBF8}      %
\definecolor{teaserline}{HTML}{D4D2EC}    %
\newsavebox{\teaserimgbox}
\newcommand{\teaserimg}[2][3cm]{%
  \sbox{\teaserimgbox}{\includegraphics[height=#1]{#2}}%
  \begin{tikzpicture}
    \clip[rounded corners=3pt] (0,0) rectangle (\wd\teaserimgbox,\ht\teaserimgbox);
    \node[anchor=south west, inner sep=0pt, outer sep=0pt] at (0,0) {\usebox{\teaserimgbox}};
  \end{tikzpicture}%
}
\newcommand{\teaserframe}[1]{%
  \begin{tikzpicture}
    \node[rounded corners=7pt, fill=teaserbg, draw=teaserline, line width=0.5pt,
          inner sep=5pt, outer sep=0pt]
      {\resizebox{\dimexpr\textwidth-10pt-0.5pt\relax}{!}{#1}};
  \end{tikzpicture}%
}

\definecolor{cvprblue}{rgb}{0.21,0.49,0.74}
\usepackage[pagebackref,breaklinks,colorlinks,allcolors=cvprblue]{hyperref}

\def\confName{CVPR}
\def\confYear{2027}

\usepackage{multirow}
\usepackage{arydshln}
\usepackage{amsmath}
\usepackage{wasysym}
\usepackage{mathtools}
\usepackage{stfloats}
\usepackage{float}

\def\confName{}
\def\confYear{}

\title{Geometry-Aware Token Reduction for Zero-Shot Monocular Depth Estimation\vspace{-0.5em}}
\author{
  Jakub Gregorek \quad 
  Paraskevas Pegios \quad 
  Balázs Dárius Szakter \quad 
  Fabio Montello \\ 
  Theodora Kontogianni \quad 
  Lazaros Nalpantidis\\ \\
  DTU - Technical University of Denmark \qquad Pioneer Centre for AI 
}

\begin{document}
\twocolumn[{%
\renewcommand\twocolumn[1][]{#1}%
\maketitle
\begin{center}
    \vspace{-22pt}
    \centering
    \captionsetup{type=figure}
    \teaserframe{%
        \teaserimg{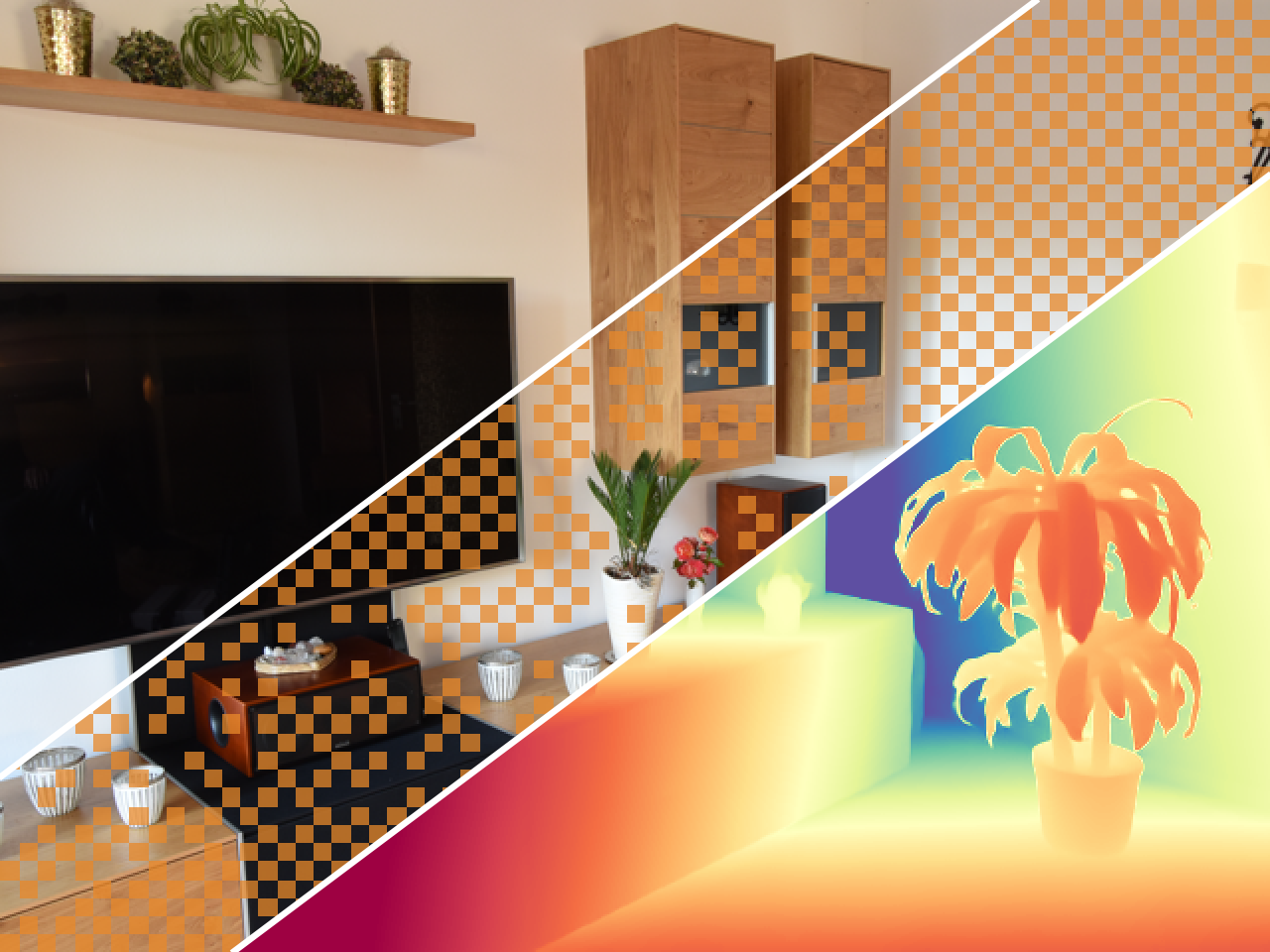}%
        \hspace{0.2cm}%
        \teaserimg{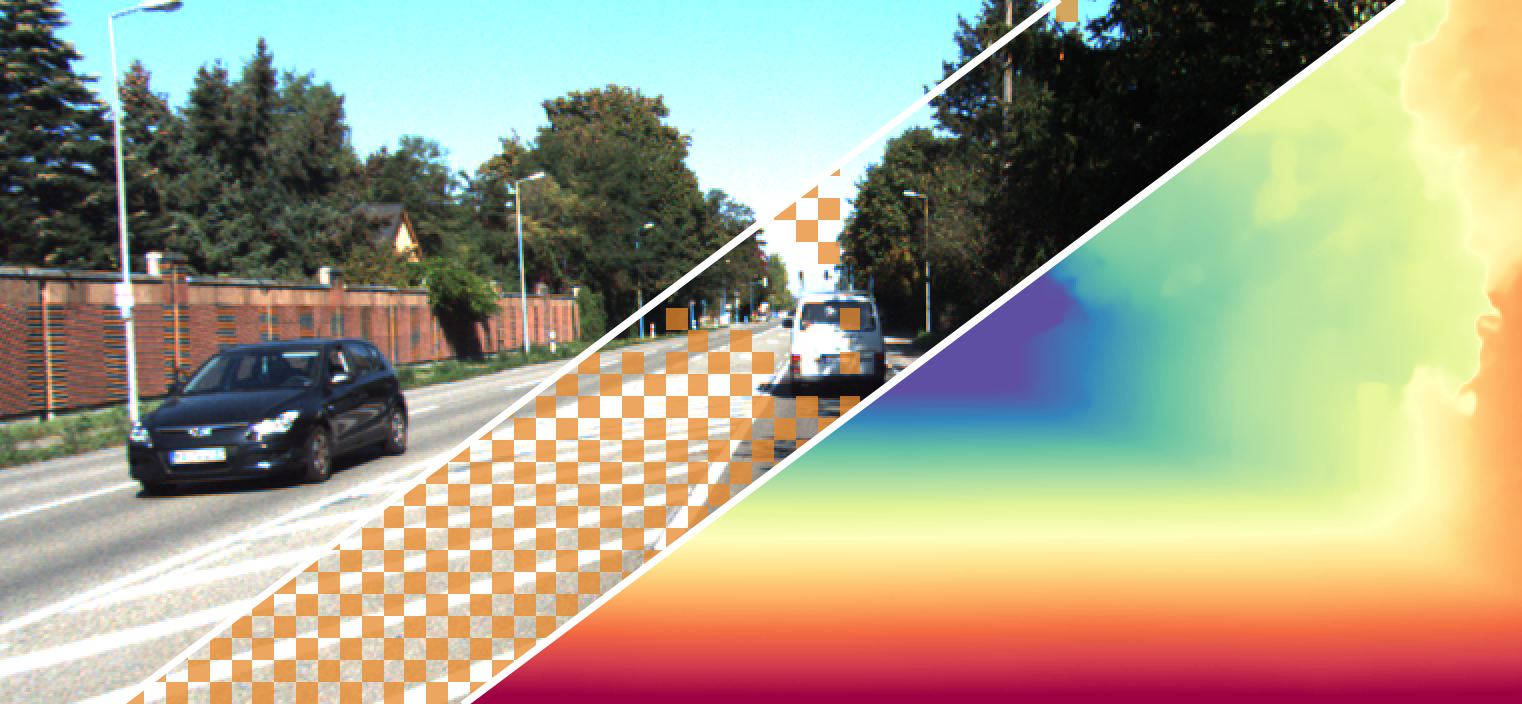}%
        \hspace{0.2cm}%
        \teaserimg{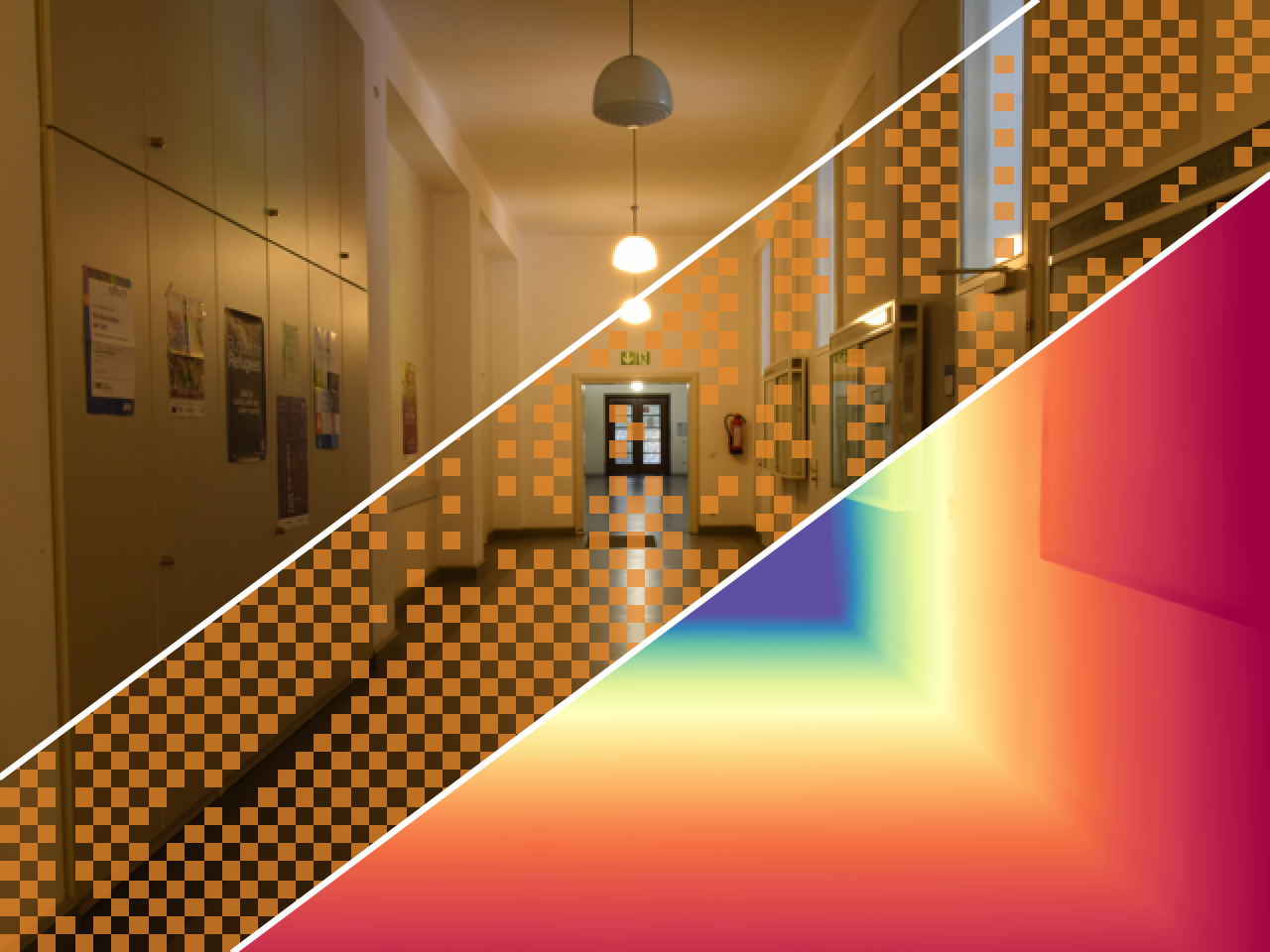}%
    }
    \caption{\textbf{Skipping tokens where geometry is simple.}
    Our approach drops tokens in the sky and on planar surfaces, such as roads, walls, 
    floors and furniture, and restores them by interpolation before the depth head. 
    Each example is split diagonally, from top left to bottom right, into the input 
    image, the dropping pattern, and the depth predicted by MoGe-2 with our approach. 
    Orange squares denote dropped tokens. The size of these regions depends on the scene, 
    so the computation adapts to each image with little effect on the predicted depth.}
    \label{fig:mainteaser}
\end{center}
}]

\begin{abstract}

Transformer-based monocular depth estimators are accurate but costly,
spending the same amount of computation on every scene regardless of its
geometric complexity. While token reduction offers a possible remedy,
existing token reduction methods ignore scene geometry.
In this work, we propose a geometry-aware token reduction approach
specifically tailored to zero-shot monocular depth estimation.
We extend frozen transformer-based depth estimators with a lightweight
classifier trained to identify planar regions and sky, which allows tokens
in these regions to be reduced following a regular pattern.
The reduced tokens are then restored through interpolation before they
reach the depth head. The approach requires no ground-truth depth and
adapts its computation to each image. Across five benchmarks, we reduce
the computation of Depth Anything~3 and MoGe-2 by up to $1.36\times$ 
and $1.19\times$, respectively, while largely preserving accuracy, 
and by up to $1.58\times$ and $1.31\times$ with sparser patterns. 
At a matched compute budget, our approach achieves the best 
accuracy--speed trade-off among the compared methods.
Project repository: \href{https://github.com/DTU-PAS/dynamic-mde}{\textit{github.com/DTU-PAS/dynamic-mde}}.
\end{abstract}    
\section{Introduction}
\begin{figure*}
	\centering
    \subfloat{\includegraphics[width = 0.2465\linewidth, height = 0.0900\linewidth]{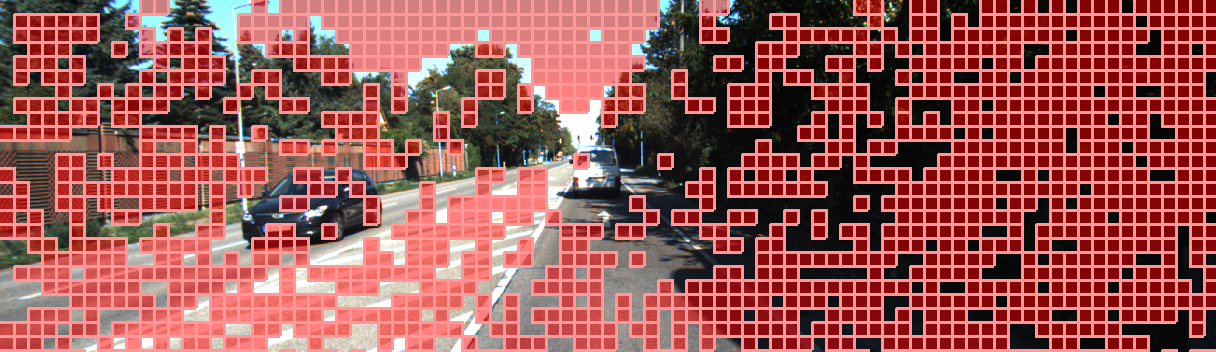}}  \vspace{1px}
    \subfloat{\includegraphics[width = 0.2465\linewidth, height = 0.0900\linewidth]{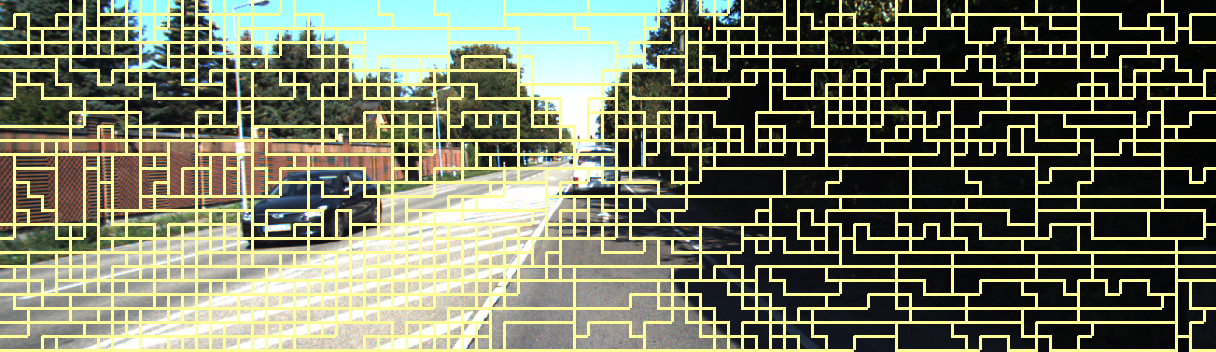}} \vspace{1px}
    \subfloat{\includegraphics[width = 0.2465\linewidth, height = 0.0900\linewidth]{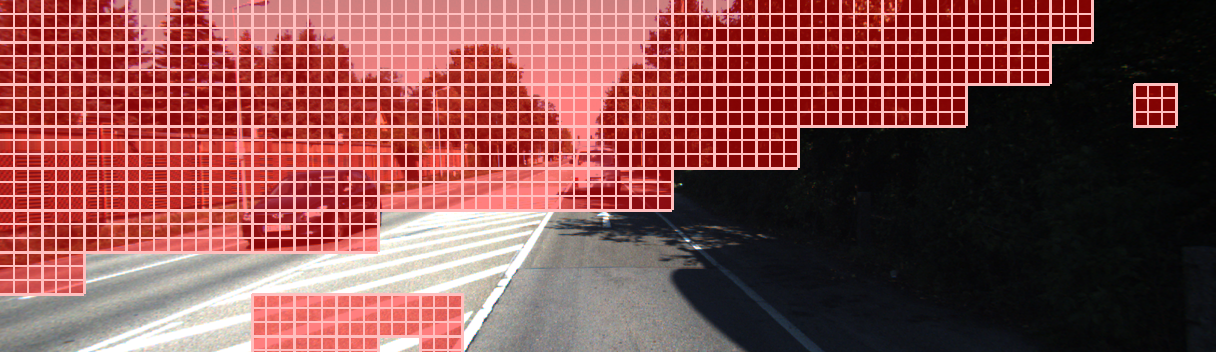}}  \vspace{1px}
    \subfloat{\includegraphics[width = 0.2465\linewidth, height = 0.0900\linewidth]{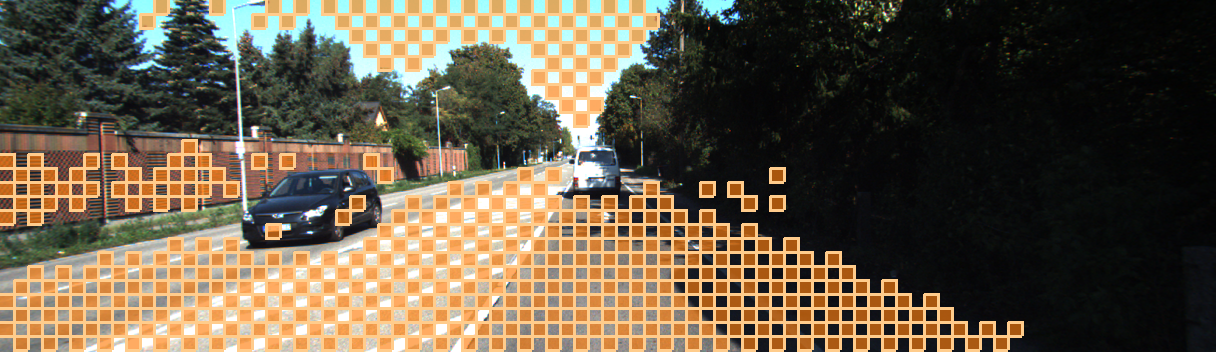}} \\
    \setcounter{subfigure}{0}
    \subfloat[ToMe~\cite{tome}]{\includegraphics[width = 0.2465\linewidth, height = 0.0900\linewidth]{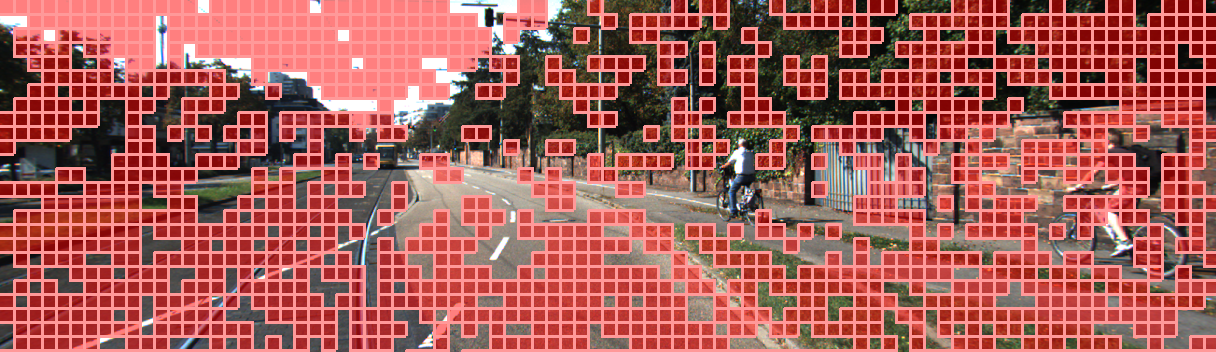}}  \vspace{1px}
    \subfloat[Expedit~\cite{expedit-dpt}]{\includegraphics[width = 0.2465\linewidth, height = 0.0900\linewidth]{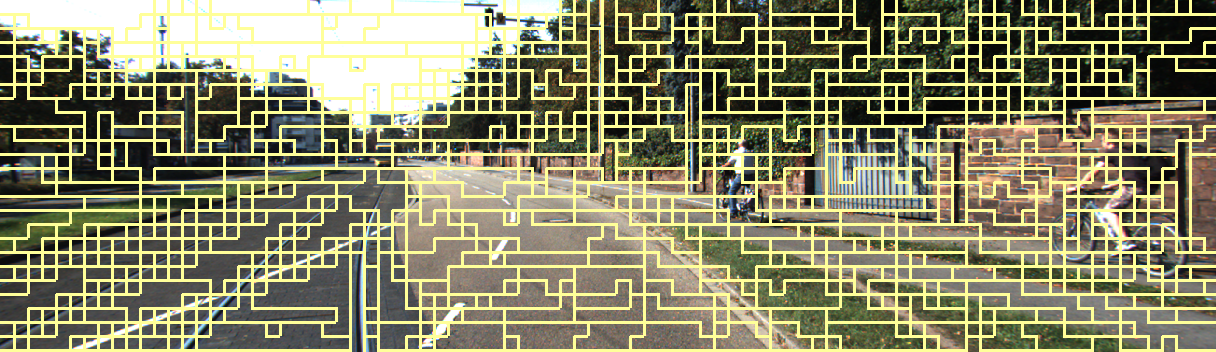}} \vspace{1px}
    \subfloat[Co-Me~\cite{come}]{\includegraphics[width = 0.2465\linewidth, height = 0.0900\linewidth]{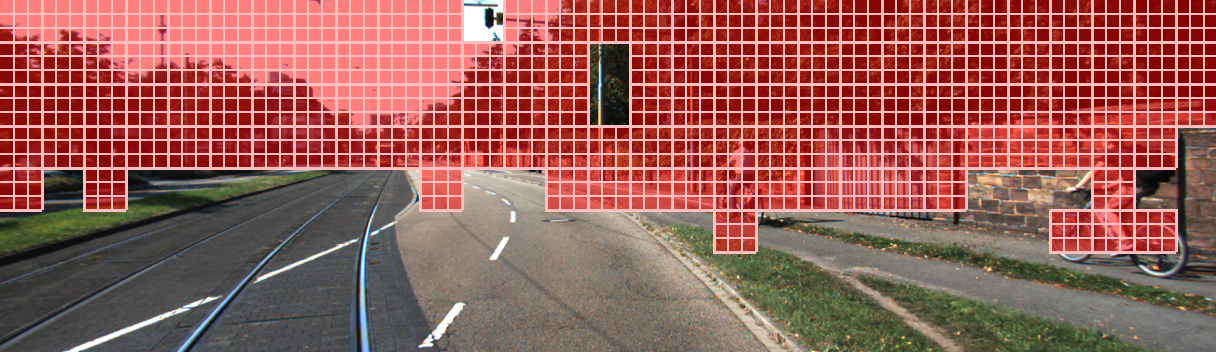}}  \vspace{1px}
    \subfloat[Ours]{\includegraphics[width = 0.2465\linewidth, height = 0.0900\linewidth]{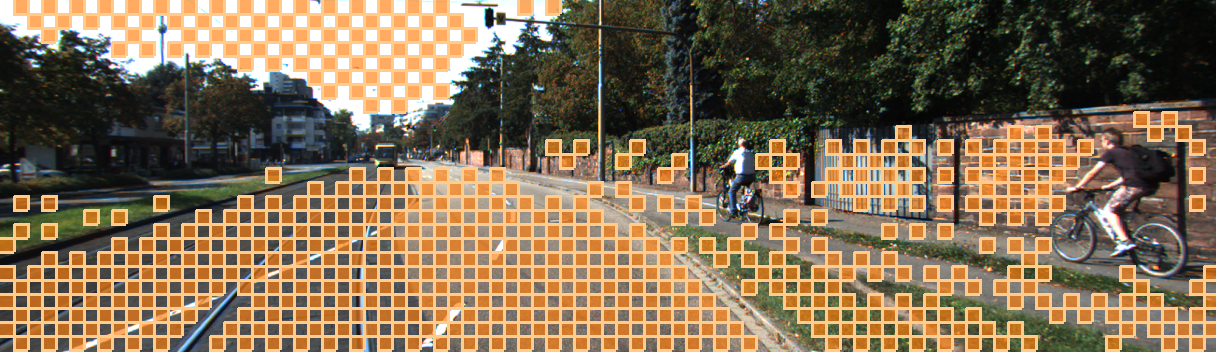}} \\
    
    \caption{\textbf{Token reduction methods.} Similarity-based ToMe~\cite{tome} 
    and clustering-based Expedit~\cite{expedit-dpt} merge tokens scattered across 
    the scene, whereas confidence-based Co-Me~\cite{come} reduces tokens in larger 
    contiguous chunks, often in sky regions. In contrast, our geometry-aware approach 
    targets only planar and sky regions and follows a simple pattern, which enables 
    efficient token recovery.
    }
    \label{fig:comparing-merging}
\end{figure*}
Monocular depth estimation recovers a dense depth map from a single RGB 
image and is a core task for applications such as robot navigation and 
autonomous driving~\cite{rajapaksha2024deep}.
Vision transformers~\cite{dosovitskiy2020image} have become the dominant 
architecture since the introduction of DPT~\cite{dpt}, and foundation models 
such as Depth Anything~\cite{yang2024depth,yang2024bdepth,depthanything3} 
and MoGe~\cite{wang2025moge,moge2,kong2026moge} have proven particularly 
effective by generalizing zero-shot to unseen indoor and outdoor scenes. 
However, this comes at a significant computational cost, since attention 
scales quadratically with the number of tokens~\cite{vaswani2017attention}. 
Very recently, distilling these models into lightweight, static models has 
been proposed~\cite{tosi2026zipdepth}, but this requires large training 
sets and often comes at a notable loss in accuracy. Additionally, techniques
such as network pruning~\cite{fastdepth,9184259,9714269} and 
quantization~\cite{quartdepth,qsca,spaq} have been proposed.
Token reduction offers an alternative that keeps the base model and instead 
reduces the number of tokens it processes~\cite{haurum2023tokens,montello2026survey}. 
Approaches that learn the reduction jointly with the model require its 
training data and compute~\cite{algm,prune-and-merge,clustvit,turbovggt}, 
which can be impractical for large foundation models. Methods based on 
similarity~\cite{tome,tomesd}, clustering~\cite{expedit-22,expedit-dpt} 
or confidence~\cite{come} avoid retraining the target model and have been 
applied to dense prediction. Yet they reduce a fixed number of tokens per 
image, ignoring scene geometry. As a result, they often merge tokens across 
depth discontinuities while leaving large redundant regions untouched. 
In addition, computing similarities or clusters at runtime adds overhead 
that can offset the reduced computation, so fewer FLOPs do not necessarily 
lead to faster inference~\cite{mpm}. Moreover, prior methods~\cite{expedit-22,expedit-dpt} 
target earlier architectures such as DPT~\cite{dpt}, while confidence-based 
methods~\cite{come} have mainly proven effective for multi-view 3D 
reconstruction models such as VGGT~\cite{vggt}, where global attention 
across many frames dominates the computation.
In this work, we focus on reducing the computational cost of state-of-the-art 
monocular depth estimators~\cite{depthanything3,moge2}. Dropping tokens is 
often considered less useful than merging for dense tasks, since 
a decoder requires a full set of tokens~\cite{revisiting-pruning,come}. 
We show that it works well for monocular depth when tokens are chosen based 
on scene geometry and restored by interpolation. In particular, we identify 
two kinds of regions that are cheap to estimate. First, planar surfaces such 
as floors, walls and roads contain no depth discontinuities. Second, the sky 
has no meaningful finite geometry, and some methods mask it out during 
training~\cite{moge2}. Building on these observations, our method reduces 
tokens in the aforementioned regions following regular patterns, as shown 
in Fig.~\ref{fig:mainteaser}. 
To this end, we propose to extend transformer-based models with a lightweight 
binary classifier that, after an early block, splits the image into keep 
and skip regions. Keep regions retain all tokens, while skip regions drop 
tokens in a checkerboard pattern, and the dropped tokens are restored by interpolation from 
their neighbors before the output head. Fig.~\ref{fig:comparing-merging} 
compares the resulting token pattern with previous approaches. 
Our approach requires no ground truth depth information but only a small 
set of RGB images and any model that predicts geometry and sky masks, 
here MoGe-2~\cite{moge2}. We train only the lightweight classifier on pseudo-labels 
while the target model remains frozen. Across five indoor and outdoor 
benchmarks, our method speeds up Depth Anything\,3~\cite{depthanything3} 
and MoGe-2~\cite{moge2} by up to $1.36\times$ and $1.19\times$ while largely
preserving accuracy, sparser token selection patterns trade accuracy for speedups 
of up to $1.58\times$ and $1.31\times$. At a matched FLOPs budget, our 
approach is the fastest among all compared methods. Our main contributions 
are the following:

\begin{enumerate}
  \item The first geometry-aware token reduction approach for zero-shot 
  monocular depth estimation, which accelerates transformer-based depth 
  estimation models without fine-tuning, and dynamically adapts the computation 
  to each input.
  \item A simple yet effective strategy, in which a lightweight classifier 
  identifies planar and sky regions, where tokens are dropped and restored 
  by interpolation.
  \item A comprehensive zero-shot evaluation across indoor and outdoor 
  benchmarks, showing that, at matched computation, our approach achieves 
  the best trade-off between accuracy and inference time compared to all 
  baselines.
  \item Ablation studies validating our design choices, including the 
  classifier position and the dropping patterns, and showing that our 
  method generalizes across model sizes.
\end{enumerate}

\begin{figure*}
    \centering
    \includegraphics[width=1\linewidth]{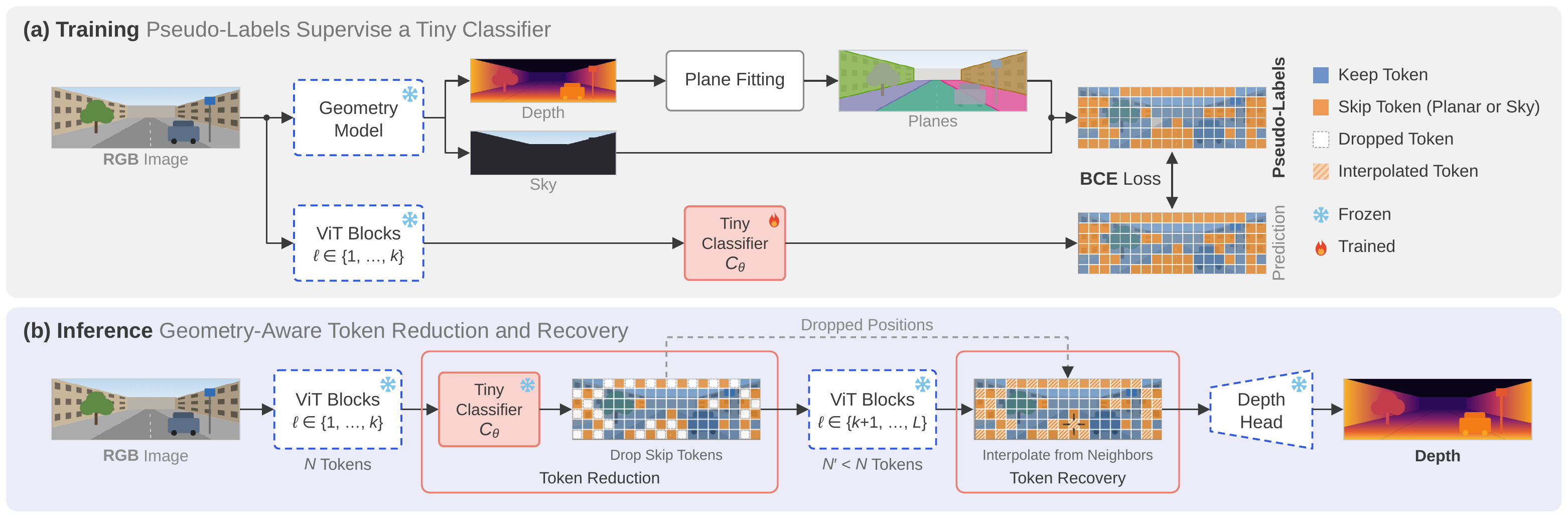}
    \caption{\textbf{Overview.} \textbf{(a)~Training}: a geometry model (MoGe-2) 
    predicts depth and sky; plane fitting and the sky mask give binary keep/skip 
    pseudo-labels, which supervise a lightweight classifier $C_\theta$ on the tokens 
    of the frozen model after block $k$. \textbf{(b)~Inference}: $C_\theta$ 
    marks skip tokens, which are dropped in a regular pattern, so blocks 
    $k{+}1,\ldots,L$ process $N' < N$ tokens; dropped tokens are recovered 
    by interpolation from retained neighbors. \textit{For simplicity, the 
    figure shows only the final block feeding the depth head; in practice, 
    the head also reads tokens from intermediate blocks, and dropped tokens 
    are recovered for each of them after block $k$.}}
    \label{fig:overview}
\end{figure*}
\section{Related Work}

\noindent\textbf{Monocular Depth Estimation with Foundation Models.} 
Since DPT~\cite{dpt}, state-of-the-art monocular depth estimators have been built 
on vision transformer backbones. Current dedicated models such as Depth 
Anything~\cite{yang2024depth,yang2024bdepth,depthanything3}, 
MoGe~\cite{wang2025moge,moge2,kong2026moge} and UniDepth~\cite{unidepth,unidepth2} 
follow this design. Marigold~\cite{Ke_2024_CVPR} and Marigold V2~\cite{pavlovic2026marigoldv2}
take advantage of Stable Diffusion 2~\cite{rombach2021highresolution} and
Qwen-Image~\cite{wu2025qwenimagetechnicalreport}, respectively.
Multi-view 3D reconstruction models~\cite{vggt,pi3,vggt-omega,mapanything} 
can also predict depth from a single image, but in the monocular setting 
they are outperformed by dedicated models.

\noindent\textbf{Token Reduction in Vision Transformers.} 
In order to reduce the quadratic burden of self-attention, one established 
approach in the transformer architecture is to reduce the number of tokens 
the network attends to. Beyond the classification task~\cite{tokentransforming,ltmp,prune-and-merge,saliencydriven}, 
custom approaches have been presented for semantic segmentation~\cite{clustvit,segformerpp,tokentransforming,expedit-dpt,ailurus,Lu_2023_CVPR,prune-and-merge,revisiting-pruning,mpm,algm,tokenadapter}, 
object detection~\cite{tokentransforming,expedit-dpt,revisiting-pruning,act}, 
human pose estimation~\cite{segformerpp}, depth estimation~\cite{come,tokentransforming,expedit-dpt}, 
3D reconstruction~\cite{fastvggt,litevggt,come,httm,spark3r,regimevggt}, 
multi-modal and spatial reasoning~\cite{mame,metom,merge3d,core,tosa,depthcache} 
and image generation~\cite{tomesd}. Traditionally, methods have used learned 
tokens~\cite{tokenlearner}, clustering~\cite{tokenpooling,tcformer,act} or 
identification of representative tokens~\cite{evit,evovit}. Bolya et 
al.~\cite{tome, tomesd} introduced ToMe, a training-free method based 
on bipartite soft matching, while Liang et al.~\cite{expedit-dpt} 
cluster and reconstruct tokens for dense prediction without fine-tuning. 
Training-free methods avoid costly retraining at the expense of prediction 
quality. Co-Me~\cite{come} narrows the gap by training only a lightweight 
confidence predictor. Similar to Co-Me, we train only a lightweight classifier
module while keeping the original model frozen.

\noindent\textbf{Token Reduction for Monocular Depth Estimation.} Only a few 
works target monocular depth directly, building on DPT~\cite{dpt}: Liang et 
al.~\cite{expedit-dpt} cluster tokens with a SLIC-inspired k-means~\cite{superpixelsamplingnet}, 
while Zeng et al.~\cite{tokentransforming} replace many-to-one merging 
with many-to-many token transformations. Efficiency methods for 3D reconstruction 
instead target global attention across frames, via token merging~\cite{fastvggt,litevggt,httm,spark3r,come,regimevggt}, 
pruning or selection~\cite{pacevggt,gotohunt}, sparse or compressed 
attention~\cite{turbovggt,flashvggt}, or bounded caches for streaming~\cite{ovggt}. 
Since cross-frame attention is not the bottleneck in the monocular setting, 
only two of them report single-view results~\cite{come,turbovggt}, with Co-Me 
being our closest baseline. Depth has also been used as a prior to guide 
merging~\cite{tosa,depthcache}, rather than as the prediction target. Token 
reduction thus remains unexplored for dedicated monocular models such as 
Depth Anything~3~\cite{depthanything3} and MoGe-2~\cite{moge2}. Unlike 
unstructured merging, which scatters merged tokens across the image, we 
reduce contiguous planar and sky regions, whose depth varies smoothly and 
can be recovered by interpolation.

\section{Method}
\label{sec:method}

Our goal is to lower the computation of a pretrained depth transformer 
without changing its weights, by processing fewer tokens in regions whose 
depth is easy to estimate. We first formalize token reduction for monocular 
depth estimation. Then, we define which tokens can be dropped, using geometric 
pseudo-labels, and describe the classifier that predicts these labels at 
inference time. Finally, we explain how we drop tokens and recover them before 
the depth head. Fig.~\ref{fig:overview} gives an overview of our approach.

\subsection{Token Reduction for MDE}

Given an RGB image $\mathbf{I} \in \mathbb{R}^{H \times W \times 3}$, a monocular 
depth estimator predicts a depth map $\mathbf{D} \in \mathbb{R}^{H \times W}$.
Current models~\cite{depthanything3,moge2} split the image into a grid of 
$h \times w$ patches of $n \times n$ pixels, with $h = H/n$ and $w = W/n$, 
and embed each patch into an $M$-dimensional token. We denote the token at 
grid position $(i,j)$ by $\mathbf{t}_{ij}$, with $i \in \{0,\ldots,h-1\}$ 
and $j \in \{0,\ldots,w-1\}$. Together with a class token, the $N = hw$ patch 
tokens form $\mathbf{T}_0 \in \mathbb{R}^{(N+1) \times M}$. 
A ViT encoder~\cite{dosovitskiy2020image} with $L$ blocks computes 
$\mathbf{T}_l = B_l(\mathbf{T}_{l-1})$, where each block $B_l$ consists of 
multi-head self-attention and an MLP. A depth head $\Phi$ predicts $\mathbf{D}$ 
from the tokens of a set of blocks $\mathcal{S} \subseteq \{1,\ldots,L\}$:
MoGe-2 uses blocks 6, 12, 18 and 24 of its 24-block ViT-L~\cite{moge2},
and Depth Anything~3 uses four intermediate blocks as well~\cite{depthanything3}. 
Within a transformer block, the cost of the attention grows quadratically 
with respect to the number of tokens, while the MLP component adds 
a linear cost. In the stack of blocks, each token removed reduces the cost 
of all subsequent blocks.
Token reduction selects, after block $k$, a set $\mathcal{K}$ of $N' < N$ 
patch tokens to retain. Blocks $k{+}1,\ldots,L$ then process only the class 
token and the tokens in $\mathcal{K}$. Since the head needs the full token grid, 
a recovery operator $R$ restores the dropped tokens for every block in $\mathcal{S}$ 
after block $k$, while blocks up to $k$ enter the head unchanged. The goal is to 
choose $\mathcal{K}$ and $R$ such that $N'$ is small and the prediction stays 
close to that of the unmodified model. Existing methods select tokens by feature 
similarity, clustering or predicted confidence, and reduce a fixed number of 
tokens per image. We instead select $\mathcal{K}$ from the geometry of the 
scene, so $N'$ varies from image to image.

\subsection{Geometric Pseudo-Labels}

Our approach rests on the observation that two kinds of regions are easier to estimate.
First, planar surfaces contain no depth discontinuities, so the tokens on them vary 
smoothly, and a dropped token can be recovered from its retained neighbors.
Planar surfaces are common indoors, \eg floors, walls, ceilings and furniture,
and outdoors, \eg roads, pavements and building facades. Second, the sky has no 
finite depth. Real-world depth sensors cannot measure it, so it is missing from the 
ground truth of most datasets, and models such as MoGe-2~\cite{moge2} are trained to 
mask it out. Sky tokens are therefore likely to be underutilized. Our experiments 
in Sec.~\ref{sec:experiments} confirm that dropping tokens in these regions, 
as indicated by the pseudo-labels, costs little accuracy.
We label these regions without depth ground truth, using a geometry model $G$ that 
predicts a 3D point map and a sky mask from a single image. We assign the 3D points 
to the patches of the $h \times w$ token grid, so that patch $(i,j)$ contains the 
points $\mathcal{P}_{ij}$ of its $n \times n$ pixels. To measure how planar a patch 
is, we compute the covariance matrix $\Sigma_{ij}$ of $\mathcal{P}_{ij}$. Its smallest 
eigenvalue $\lambda_{\min}$ is the variance of the points along the normal of the 
best-fitting plane. We normalize its square root by the mean depth $\bar{d}_{ij}$ 
of the patch, which makes the measure independent of the distance to the camera and 
of the scale of the scene:
\begin{equation}
    \rho_{ij} = \frac{\sqrt{\lambda_{\min}(\Sigma_{ij})}}{\bar{d}_{ij}}.
    \label{eq:planarity}
\end{equation}
We label a patch as \emph{skip} if it is planar or sky, and as \emph{keep} otherwise:
\begin{equation}
    y_{ij} = \mathbf{1}\left[\rho_{ij} < \tau \;\lor\; s_{ij} \ge 0.9\right],
    \label{eq:labels}
\end{equation}
where $s_{ij}$ is the fraction of pixels in patch $(i,j)$ that $G$ masks out as sky.
More details on selecting the planarity threshold $\tau$ are provided in 
the implementation details.

\subsection{Token Classifier}\label{sec:token-classifier}

Running $G$ at inference time would cost as much as a full depth prediction.
We therefore predict the labels from the target model's own tokens after block $k$
with a lightweight classifier $C_\theta$, attached to the depth estimation model.
The classifier outputs the probability $p_{ij} = C_\theta(\mathbf{t}_{ij})$ that
a token belongs to a skip region. At inference time, a token is marked as skip, 
$m_{ij} = 1$, if $p_{ij} > 0.5$. The classifier constitutes the only trainable
part of our method; the depth estimation model always stays frozen. 
To train the classifier, we run the target model up to block $k$ and pair every 
patch token with its pseudo-label, which gives the training set 
$\mathcal{D} = \{(\mathbf{t}_{ij}, y_{ij})\}$.

\subsection{Token Dropping and Recovery}

\noindent\textbf{Dropping.}
Dropping all tokens of a skip region would leave nothing to recover them from.
We therefore drop skip tokens according to a regular pattern, and retain all 
keep tokens:
\begin{equation}
    \mathcal{K} = \big\{(i,j) \;:\; m_{ij} = 0 \;\lor\; (i+j) \bmod (\zeta + 1) = 0\big\}.
    \label{eq:dropping-pattern}
\end{equation}
The parameter $\zeta$ in Eq.~\eqref{eq:dropping-pattern} controls the sparsity of the 
pattern: within a skip region, a fraction of $\zeta/(\zeta+1)$ of the tokens is 
dropped, \ie about 50\%, 67\% and 75\% for $\zeta = 1, 2, 3$. For $\zeta = 1$, 
the pattern is a checkerboard; larger values give sparser diagonal patterns, 
see Fig.~\ref{fig:reduction-checker} in the appendix. The number of retained tokens 
$N' = |\mathcal{K}|$ thus depends on the size of the skip regions in each image.

\noindent\textbf{Recovery.}
For every block in $\mathcal{S}$ after block $k$, $R$ restores the full token grid
from the processed tokens $\mathbf{t}'_{ij}$, $(i,j) \in \mathcal{K}$.
For a dropped token at $(i,j)$, let $\mathbf{t}'_{d}$ be the closest retained token
in direction $d \in \{\text{up}, \text{down}, \text{left}, \text{right}\}$, at grid 
distance $\delta_d$. $R$ copies retained tokens to their grid positions and interpolates 
dropped tokens as the inverse-distance-weighted average of these neighbors:
\begin{equation}
    \hat{\mathbf{t}}_{ij} =
    \begin{cases}
        \mathbf{t}'_{ij} & \text{if } (i,j) \in \mathcal{K}, \\[2pt]
        \dfrac{\sum_d \delta_d^{-1}\, \mathbf{t}'_d}{\sum_d \delta_d^{-1}} & \text{otherwise.}
    \end{cases}
    \label{eq:recovery}
\end{equation}
For $\zeta = 1$, all four neighbors are at distance one, and Eq.~\ref{eq:recovery} 
reduces to their mean. At the image border, the sums run over the available directions 
only. Unlike the split operator of Co-Me~\cite{come}, which copies a merged token
to all positions of its group, $R$ interpolates each dropped token from its retained 
neighbors. Recovery has no parameters, and its cost is negligible compared to a 
transformer block.

\begin{table*}
\centering
\caption{\textbf{Quantitative results} comparing our approach with other token
reduction methods. We achieve speedups of up to $1.31\times$ for MoGe-2 and up 
to $1.58\times$ for Depth Anything~3 with sparser token retention patterns ($\zeta = 3$).
While the performance is mostly preserved for $\zeta = 1$, it deterorates for $\zeta \in \{2, 3\}$.
}
\label{tab:main-table}
\resizebox{\textwidth}{!}{%
\begin{tabular}{l cccc cccc cccc cccc cccc}
\toprule
& \multicolumn{4}{c}{DIODE} & \multicolumn{4}{c}{KITTI} & \multicolumn{4}{c}{DDAD} & \multicolumn{4}{c}{iBims-1} & \multicolumn{4}{c}{NYUv2} \\
\cmidrule(lr){2-5} \cmidrule(lr){6-9} \cmidrule(lr){10-13} \cmidrule(lr){14-17} \cmidrule(lr){18-21}
Model
& AbsRel$\downarrow$ & $\delta_1$ $\uparrow$ & Speedup$\uparrow$ & TFLOPs$\downarrow$
& AbsRel$\downarrow$ & $\delta_1$ $\uparrow$ & Speedup$\uparrow$ & TFLOPs$\downarrow$
& AbsRel$\downarrow$ & $\delta_1$ $\uparrow$ & Speedup$\uparrow$ & TFLOPs$\downarrow$
& AbsRel$\downarrow$ & $\delta_1$ $\uparrow$ & Speedup$\uparrow$ & TFLOPs$\downarrow$
& AbsRel$\downarrow$ & $\delta_1$ $\uparrow$ & Speedup$\uparrow$ & TFLOPs$\downarrow$ \\
\midrule
\rowcolor{gray!15}\textcolor{black!60}{DA3 Giant~\cite{depthanything3}} %
& \textcolor{black!60}{6.780} & \textcolor{black!60}{93.649} & \textcolor{black!60}{1.00$\times$} & \textcolor{black!60}{15.70}
& \textcolor{black!60}{6.532} & \textcolor{black!60}{96.586} & \textcolor{black!60}{1.00$\times$} & \textcolor{black!60}{7.72}
& \textcolor{black!60}{15.407} & \textcolor{black!60}{80.603} & \textcolor{black!60}{1.00$\times$} & \textcolor{black!60}{70.49}
& \textcolor{black!60}{3.112} & \textcolor{black!60}{98.238} & \textcolor{black!60}{1.00$\times$} & \textcolor{black!60}{5.24}
& \textcolor{black!60}{4.287} & \textcolor{black!60}{96.994} & \textcolor{black!60}{1.00$\times$} & \textcolor{black!60}{5.24} \\
\quad + ToMe~\cite{tome}~\textcolor{gray}{\scriptsize (ICLR '23)} %
& 7.012 & 93.633 & 1.01$\times$ & 11.72
& \underline{7.069} & \underline{96.077} & 0.95$\times$ & 5.94
& 15.480 & 80.341 & 1.00$\times$ & 49.08
& 3.480 & \textbf{98.280} & 0.86$\times$ & 4.07
& \textbf{4.570} & \textbf{96.806} & 0.87$\times$ & 4.07 \\
\quad + ToMe-SD~\cite{tomesd}~\textcolor{gray}{\scriptsize (CVPRW '23)} %
& 7.878 & 92.817 & 1.09$\times$ & 11.49
& 9.885 & 91.304 & 1.01$\times$ & 6.04
& \textbf{14.902} & \textbf{81.898} & 1.24$\times$ & 42.30
& 4.420 & 97.651 & 0.96$\times$ & 4.21
& 6.793 & 94.644 & 0.96$\times$ & 4.21 \\
\quad + Expedit~\cite{expedit-dpt}~\textcolor{gray}{\scriptsize (TPAMI '23)} %
& 7.676 & 93.295 & \textbf{1.26$\times$} & \textbf{9.44}
& 8.896 & 92.916 & \textbf{1.18$\times$} & \textbf{4.89}
& 15.366 & 80.659 & 1.31$\times$ & 38.59
& 4.513 & 96.746 & \textbf{1.17$\times$} & \textbf{3.28}
& 6.594 & 94.531 & \textbf{1.16$\times$} & \textbf{3.28} \\
\quad + Co-Me~\cite{come}~\textcolor{gray}{\scriptsize (CVPR '26)} %
& 13.530 & 85.507 & 1.15$\times$ & 10.99
& 16.283 & 77.219 & \underline{1.17$\times$} & \underline{5.52}
& 20.458 & 71.709 & 1.25$\times$ & 42.75
& 11.400 & 85.573 & 1.04$\times$ & 3.93
& 8.221 & 91.680 & 1.04$\times$ & 3.93 \\
\rowcolor{blue!8}\quad + Ours w/ $\zeta=1$ %
& \textbf{6.793} & \textbf{93.899} & 1.16$\times$ & 12.32
& \textbf{6.893} & \textbf{96.232} & 1.10$\times$ & 6.32
& \underline{15.209} & \underline{81.063} & 1.36$\times$ & 45.02
& \textbf{3.215} & \underline{98.274} & 1.04$\times$ & 4.22
& \underline{4.701} & \underline{96.678} & 1.05$\times$ & 4.08 \\
\rowcolor{blue!8}\quad + Ours w/ $\zeta=2$ %
& \underline{6.871} & \underline{93.898} & 1.22$\times$ & 11.29
& 7.074 & 95.870 & 1.14$\times$ & 5.88
& 15.344 & 80.739 & \underline{1.51$\times$} & \underline{38.21}
& \underline{3.323} & 98.266 & 1.07$\times$ & 3.89
& 5.154 & 96.441 & 1.09$\times$ & 3.72 \\
\rowcolor{blue!8}\quad + Ours w/ $\zeta=3$ %
& 7.042 & 93.729 & \underline{1.25$\times$} & \underline{10.80}
& 7.472 & 95.187 & 1.16$\times$ & 5.66
& 15.581 & 80.318 & \textbf{1.58$\times$} & \textbf{35.12}
& 3.490 & 98.191 & \underline{1.09$\times$} & \underline{3.73}
& 5.595 & 95.947 & \underline{1.12$\times$} & \underline{3.54} \\
\midrule
\rowcolor{gray!15}\textcolor{black!60}{MoGe-2 Large~\cite{moge2}} %
& \textcolor{black!60}{5.293} & \textcolor{black!60}{96.095} & \textcolor{black!60}{1.00$\times$} & \textcolor{black!60}{4.21}
& \textcolor{black!60}{5.510} & \textcolor{black!60}{97.514} & \textcolor{black!60}{1.00$\times$} & \textcolor{black!60}{4.21}
& \textcolor{black!60}{10.357} & \textcolor{black!60}{90.638} & \textcolor{black!60}{1.00$\times$} & \textcolor{black!60}{4.30}
& \textcolor{black!60}{2.792} & \textcolor{black!60}{98.757} & \textcolor{black!60}{1.00$\times$} & \textcolor{black!60}{4.21}
& \textcolor{black!60}{3.662} & \textcolor{black!60}{97.837} & \textcolor{black!60}{1.00$\times$} & \textcolor{black!60}{4.21} \\
\quad + ToMe~\cite{tome}~\textcolor{gray}{\scriptsize (ICLR '23)} %
& 5.501 & \underline{95.957} & 0.92$\times$ & 3.16
& 5.904 & 97.067 & 0.93$\times$ & 3.15
& \textbf{10.593} & 90.195 & 0.91$\times$ & 3.24
& \textbf{2.844} & 98.717 & 0.93$\times$ & 3.16
& \textbf{3.742} & \textbf{97.821} & 0.98$\times$ & 3.16 \\
\quad + ToMe-SD~\cite{tomesd}~\textcolor{gray}{\scriptsize (CVPRW '23)} %
& 6.277 & 95.211 & 1.03$\times$ & 3.02
& 7.800 & 95.237 & 1.04$\times$ & \underline{3.02}
& 11.991 & 88.073 & 1.03$\times$ & 3.08
& 3.413 & 98.422 & 1.05$\times$ & 3.02
& 4.736 & 96.860 & 1.05$\times$ & 3.02 \\
\quad + Expedit~\cite{expedit-dpt}~\textcolor{gray}{\scriptsize (TPAMI '23)} %
& 6.178 & 95.139 & 1.03$\times$ & \underline{2.81}
& 6.628 & 96.168 & 1.04$\times$ & \textbf{2.81}
& 11.727 & 88.127 & 1.03$\times$ & \textbf{2.84}
& 3.120 & 98.549 & 1.05$\times$ & \underline{2.81}
& 4.103 & 97.394 & 1.06$\times$ & 2.81 \\
\rowcolor{blue!8}\quad + Ours w/ $\zeta=1$ %
& \textbf{5.353} & \textbf{96.015} & 1.15$\times$ & 3.22
& \textbf{5.709} & \textbf{97.408} & 1.11$\times$ & 3.40
& \underline{10.690} & \textbf{90.371} & 1.14$\times$ & 3.29
& \underline{2.947} & \textbf{98.738} & 1.19$\times$ & 3.18
& \underline{3.947} & \underline{97.662} & 1.18$\times$ & 2.98 \\
\rowcolor{blue!8}\quad + Ours w/ $\zeta=2$ %
& \underline{5.490} & 95.843 & \underline{1.20$\times$} & 2.94
& \underline{5.812} & \underline{97.350} & \underline{1.17$\times$} & 3.16
& 10.838 & \underline{90.218} & \underline{1.19$\times$} & 2.99
& 3.058 & \underline{98.727} & \underline{1.23$\times$} & 2.89
& 4.571 & 96.894 & \underline{1.27$\times$} & \underline{2.63} \\
\rowcolor{blue!8}\quad + Ours w/ $\zeta=3$ %
& 5.635 & 95.838 & \textbf{1.23$\times$} & \textbf{2.80}
& 5.951 & 97.206 & \textbf{1.20$\times$} & 3.04
& 11.211 & 89.634 & \textbf{1.21$\times$} & \underline{2.85}
& 3.241 & 98.644 & \textbf{1.26$\times$} & \textbf{2.75}
& 6.912 & 93.190 & \textbf{1.31$\times$} & \textbf{2.47} \\
\bottomrule
\end{tabular}%
}
\end{table*}

\begin{table*}
\centering
\caption{\textbf{Performance vs.\ inference time trade-off.} For a fair comparison,
the computation budget of each baseline is matched per dataset to the average TFLOPs of our approach (with $\zeta=1$).}
\label{tab:main-speedup}
\resizebox{\textwidth}{!}{%
\begin{tabular}{l ccc ccc ccc ccc ccc}
\toprule
& \multicolumn{3}{c}{DIODE} & \multicolumn{3}{c}{KITTI} & \multicolumn{3}{c}{DDAD} & \multicolumn{3}{c}{iBims-1} & \multicolumn{3}{c}{NYUv2} \\
\cmidrule(lr){2-4} \cmidrule(lr){5-7} \cmidrule(lr){8-10} \cmidrule(lr){11-13} \cmidrule(lr){14-16}
Model
& AbsRel$\downarrow$ & FPS$\uparrow$ & Time$\downarrow$
& AbsRel$\downarrow$ & FPS$\uparrow$ & Time$\downarrow$
& AbsRel$\downarrow$ & FPS$\uparrow$ & Time$\downarrow$
& AbsRel$\downarrow$ & FPS$\uparrow$ & Time$\downarrow$
& AbsRel$\downarrow$ & FPS$\uparrow$ & Time$\downarrow$ \\
\midrule
\rowcolor{gray!15}\textcolor{black!60}{DA3 Giant~\cite{depthanything3}} %
& \textcolor{black!60}{6.780} & \textcolor{black!60}{6.4} & \textcolor{black!60}{156.4}
& \textcolor{black!60}{6.532} & \textcolor{black!60}{11.6} & \textcolor{black!60}{86.1}
& \textcolor{black!60}{15.407} & \textcolor{black!60}{1.7} & \textcolor{black!60}{581.0}
& \textcolor{black!60}{3.112} & \textcolor{black!60}{15.6} & \textcolor{black!60}{64.0}
& \textcolor{black!60}{4.287} & \textcolor{black!60}{15.7} & \textcolor{black!60}{63.5} \\
\quad + ToMe~\cite{tome}~\textcolor{gray}{\scriptsize (ICLR '23)} %
& \underline{6.846} & 6.3 & 159.2
& \textbf{6.828} & 10.7 & 93.8
& 15.579 & 1.9 & 539.0
& \underline{3.322} & 13.6 & 73.6
& \textbf{4.566} & 13.8 & 72.6 \\
\quad + ToMe-SD~\cite{tomesd}~\textcolor{gray}{\scriptsize (CVPRW '23)} %
& 7.442 & 6.7 & 148.3
& 8.582 & 11.4 & 87.4
& \textbf{14.671} & \underline{2.1} & \underline{479.9}
& 4.425 & 15.0 & 66.5
& 8.538 & 15.2 & 65.8 \\
\quad + Expedit~\cite{expedit-dpt}~\textcolor{gray}{\scriptsize (TPAMI '23)} %
& 7.282 & \underline{6.9} & \underline{144.7}
& 8.388 & 12.2 & 81.8
& 15.360 & 2.0 & 501.8
& 4.002 & 15.7 & 63.7
& 5.414 & 16.2 & 61.6 \\
\quad + Co-Me~\cite{come}~\textcolor{gray}{\scriptsize (CVPR '26)} %
& 11.626 & 6.8 & 147.7
& 10.899 & \underline{12.6} & \underline{79.4}
& 19.383 & \underline{2.1} & 485.7
& 9.370 & \underline{16.0} & \underline{62.3}
& 7.364 & \underline{16.3} & \underline{61.4} \\
\rowcolor{blue!8}\quad + Ours %
& \textbf{6.793} & \textbf{7.4} & \textbf{134.9}
& \underline{6.893} & \textbf{12.7} & \textbf{78.4}
& \underline{15.209} & \textbf{2.3} & \textbf{428.2}
& \textbf{3.215} & \textbf{16.3} & \textbf{61.4}
& \underline{4.701} & \textbf{16.6} & \textbf{60.4} \\
\midrule
\rowcolor{gray!15}\textcolor{black!60}{MoGe-2 Large~\cite{moge2}} %
& \textcolor{black!60}{5.293} & \textcolor{black!60}{25.7} & \textcolor{black!60}{38.9}
& \textcolor{black!60}{5.510} & \textcolor{black!60}{25.8} & \textcolor{black!60}{38.8}
& \textcolor{black!60}{10.357} & \textcolor{black!60}{24.6} & \textcolor{black!60}{40.7}
& \textcolor{black!60}{2.792} & \textcolor{black!60}{25.9} & \textcolor{black!60}{38.5}
& \textcolor{black!60}{3.662} & \textcolor{black!60}{26.7} & \textcolor{black!60}{37.5} \\
\quad + ToMe~\cite{tome}~\textcolor{gray}{\scriptsize (ICLR '23)} %
& \underline{5.431} & 23.6 & 42.4
& \underline{5.711} & 22.8 & 43.9
& \textbf{10.545} & 22.3 & 44.9
& \textbf{2.851} & 24.1 & 41.5
& \textbf{3.788} & 26.1 & 38.3 \\
\quad + ToMe-SD~\cite{tomesd}~\textcolor{gray}{\scriptsize (CVPRW '23)} %
& 5.897 & \underline{26.3} & \underline{38.0}
& 6.328 & \underline{26.3} & \underline{38.1}
& 11.242 & \underline{25.1} & \underline{39.8}
& 3.206 & \underline{27.0} & \underline{37.1}
& 4.930 & \underline{28.8} & \underline{34.8} \\
\quad + Expedit~\cite{expedit-dpt}~\textcolor{gray}{\scriptsize (TPAMI '23)} %
& 5.666 & 23.7 & 42.2
& 6.008 & 23.3 & 43.0
& 11.137 & 22.8 & 43.9
& 3.041 & 24.5 & 40.9
& 4.055 & 27.9 & 35.8 \\
\rowcolor{blue!8}\quad + Ours %
& \textbf{5.353} & \textbf{29.5} & \textbf{33.9}
& \textbf{5.709} & \textbf{28.5} & \textbf{35.1}
& \underline{10.690} & \textbf{28.1} & \textbf{35.6}
& \underline{2.947} & \textbf{31.0} & \textbf{32.3}
& \underline{3.947} & \textbf{31.5} & \textbf{31.8} \\
\bottomrule
\end{tabular}%
}
\end{table*}
\begin{figure}
    \centering
    \includegraphics[width=\columnwidth]{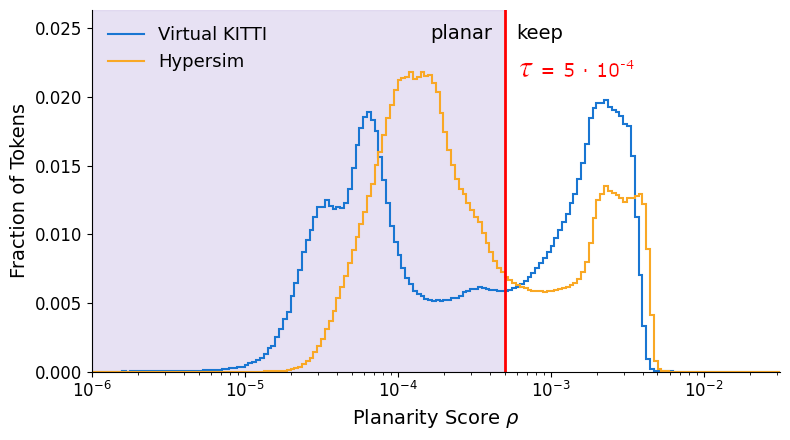}
    \caption{
        \textbf{Distribution of Planarity Score $\rho$} for Virtual 
        KITTI 2~\cite{vkitti2-dataset} and Hypersim~\cite{hypersim-dataset}. 
        Note that the x-axis has a logarithmic scale. The planarity threshold 
        $\tau$ separates \textit{skip} and \textit{keep} regions.
    }
    \label{fig:planarity-dist}
\end{figure}
\begin{figure}
    \centering
    \includegraphics[width=\columnwidth]{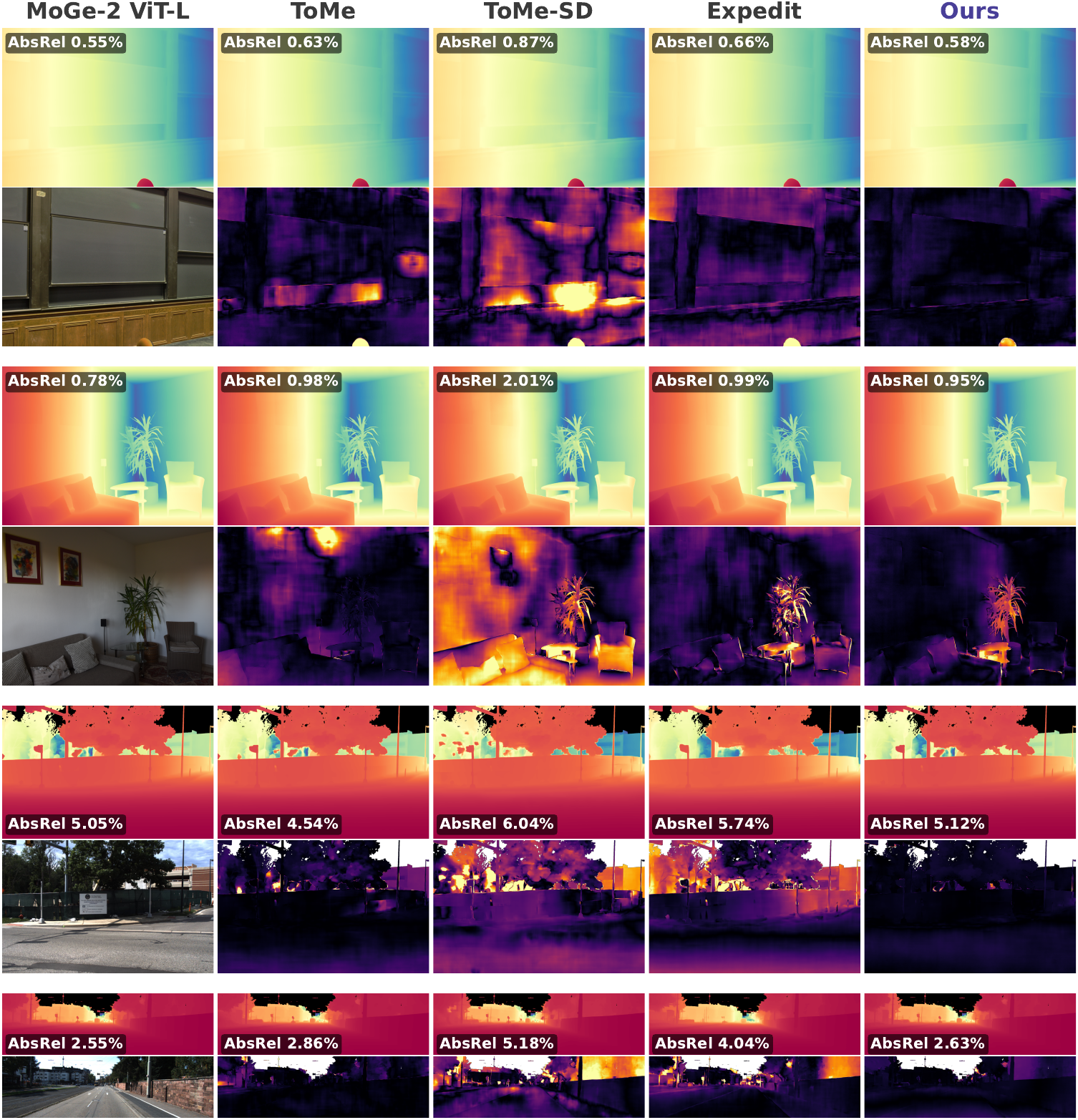}
    \caption{\textbf{Qualitative examples} comparing MoGe-2 Large with and without token reduction. 
    For models with token reduction, we show depth maps (upper rows) and differences with respect 
    to the model without token reduction (lower rows).}
    \label{fig:qualitative-examples-moge2}
\end{figure}
\begin{figure}
    \centering
    \includegraphics[width=\columnwidth]{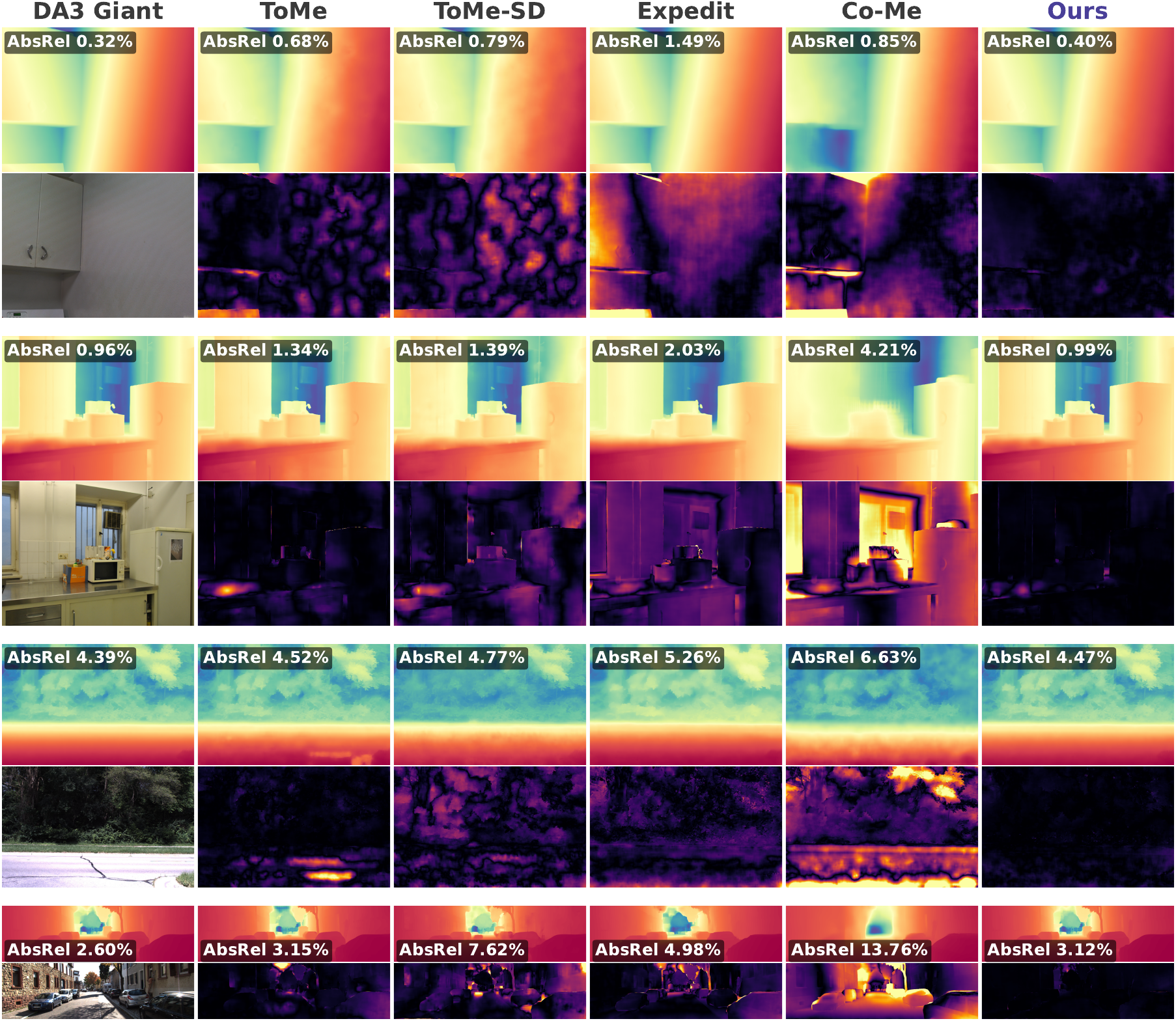}
    \caption{\textbf{Qualitative examples} comparing Depth Anything~3 Giant with and
    without token reduction. For models with token reduction, we show depth maps (upper rows)
    and differences with respect to the model without token reduction (lower rows).}
    \label{fig:qualitative-examples-da3}
\end{figure}
\section{Experiments}
\label{sec:experiments}

\noindent\textbf{Implementation Details.}
We train our lightweight classifier on pseudo-labels extracted from two synthetic 
datasets: Hypersim~\cite{hypersim-dataset} and Virtual KITTI 2~\cite{vkitti2-dataset}. 
For Hypersim~\cite{hypersim-dataset}, we use only images with complete scene 
geometry and follow the official training and validation splits. For Virtual 
KITTI 2, we use Scene20 for validation and the remaining scenes for training.
We use MoGe-2~\cite{moge2} Large as $G$, since it predicts 
both geometry and sky masks. To produce the pseudo-labels using $G$,
we select the planarity threshold $\tau$ from the distribution of $\rho_{ij}$ 
on the two training datasets, cf. Fig.~\ref{fig:planarity-dist}. The distribution 
has two peaks. The first, around $10^{-4}$, comes from patches on a single surface, 
such as roads, walls, floors and table tops. The second, around $2 \times 10^{-3}$, 
comes from patches whose points spread in all three directions, such as vegetation, 
vehicles, clutter and object boundaries. We set $\tau = 5 \times 10^{-4}$, in the 
valley between the two peaks, so that the threshold separates the two populations.
We apply token reduction to MoGe-2~\cite{moge2} and Depth Anything~3~\cite{depthanything3} 
(Giant 1.1 checkpoint). In most of the experiments, we assume the reduction point
$k = 6$ and in ablations we provide plots of its impact on the performance vs.\ 
computation trade-off. Our lightweight 
classifier $C_\theta$ is a two-layer MLP with a GELU activation and a hidden 
dimension of 256. The input dimension matches the token embedding dimension $M$, 
which results in only 0.263 and 0.394 million parameters for MoGe-2 Large 
and Depth Anything~3 Giant, respectively. This increases the parameter count of the depth 
estimators by only $0.08\%$ and $0.03\%$. We train the classifier for 10 epochs 
on $\mathcal{D}$ with the binary cross-entropy loss, AdamW optimizer, learning 
rate of $0.001$, cosine annealing learning rate schedule and a batch size of 8. 
Training takes approximately 1.5 hours on a single consumer-grade GPU. After each 
epoch, we evaluate on the validation splits and keep the checkpoint with the best 
accuracy.

\noindent\textbf{Evaluation Protocol.} We evaluate our approach
on two indoor datasets: IBims-1~\cite{ibims-dataset} and NYUv2~\cite{nyuv2-dataset}, 
two outdoor datasets: KITTI~\cite{kitti-dataset} and DDAD~\cite{ddad-dataset},
and one mixed dataset: DIODE~\cite{diode-dataset}. We evaluate on all 100 images 
from IBims-1, the test set of NYUv2, and the validation sets of KITTI, DDAD and DIODE. 
We mask out depth edges in DIODE following~\cite{ppd}. Before computing the 
performance metrics, we align the predictions to the ground truth in scale and shift. 
The evaluation on all datasets is performed at their full resolution.
Following standard practice, we report the following metrics: 
$\text{AbsRel} = \frac{1}{H \times W}\sum_i^H\sum_j^W\lvert\frac{\mathbf{d}_{ij} - \mathbf{g}_{ij}}{\mathbf{g}_{ij}}\rvert$,
where $\mathbf{d}_{ij}$ and $\mathbf{g}_{ij}$ denote the predicted and
ground-truth depth, and $\delta_1$, the fraction of pixels whose prediction 
is within 25\% of the ground truth, 
\ie $\max\left(\frac{\mathbf{d}_{ij}}{\mathbf{g}_{ij}},\frac{\mathbf{g}_{ij}}{\mathbf{d}_{ij}}\right) < 1.25$.
We report both metrics in \% ($\times 10^2$). Inference time, FPS and speedups 
are measured on an NVIDIA GeForce RTX 5090 GPU.

\noindent\textbf{Comparison with Other Methods.}
We compare our approach with other recent token reduction methods, such as 
ToMe~\cite{tome}, ToMe-SD~\cite{tomesd}, Expedit~\cite{expedit-dpt} and 
Co-Me~\cite{come}, which is conceptually the most similar to ours. 
Co-Me trains a lightweight confidence predictor and merges the 
lowest-confidence token groups. Token recovery copies the values of 
the merged tokens to all positions of the merged group. We evaluate 
Co-Me applied only to Depth Anything 3, since there is no publicly 
available checkpoint for MoGe-2. ToMe uses cosine similarity of attention 
keys to find the most similar token pairs between even and odd tokens. 
The best matches are subsequently merged. ToMe was designed mainly 
for classification tasks and does not recover merged tokens. ToMe-SD 
extends the method with token recovery, copying merged values back, 
which makes it suitable for dense prediction and diffusion. Expedit 
performs local k-means clustering using L2 similarity with temperature 
softmax and uses weighted reconstruction. Fig.~\ref{fig:comparing-merging} 
compares the reduction patterns of these methods with that of our approach. 
Quantitative results are presented in Tab.~\ref{tab:main-table}, where our 
method achieves speedups of up to 36\% when applied to Depth Anything~3 Giant 
and up to 19\% when applied to MoGe-2 Large. Sparser patterns 
($\zeta > 1$) further increase the speedups to up to 58\% for 
DA3 and 31\% for MoGe-2, at the cost of lower accuracy. Qualitative results 
are presented in Figs.~\ref{fig:qualitative-examples-moge2} 
and~\ref{fig:qualitative-examples-da3}.

\begin{figure*}[t]
	\centering
    \subfloat{\includegraphics[width = 1\linewidth]{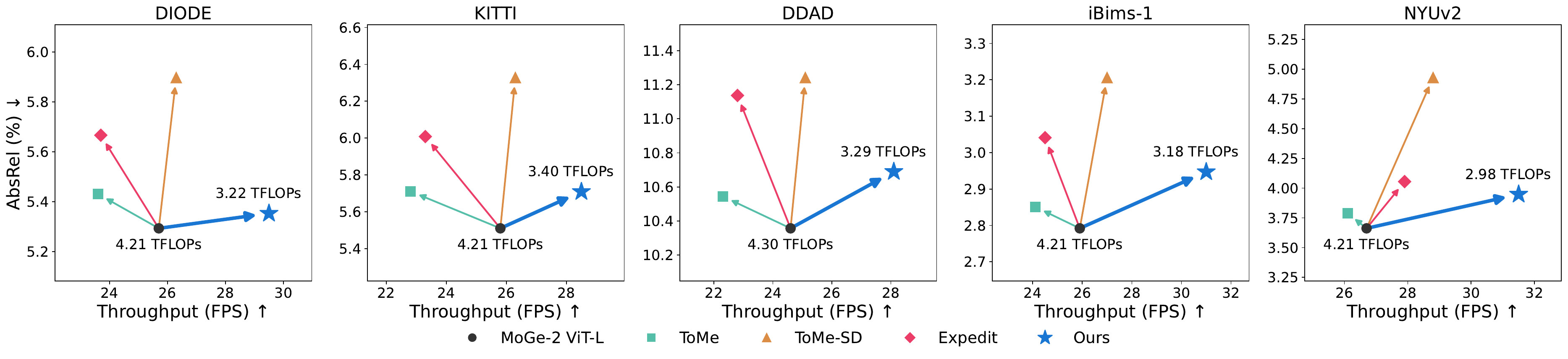}} 
    \caption{\textbf{Performance vs.\ throughput trade-off.} The computation of each 
    baseline is matched per dataset to the average TFLOPs of our approach. The plots display
    results for MoGe-2 Large.
    }
    \label{fig:performance-inference}
\end{figure*}

\noindent\textbf{Performance vs.\ Speedup Trade-off.} 
While the baseline methods by default reduce 50\% of tokens, our 
approach reduces tokens dynamically depending on the scene.
For the default $\zeta = 1$, our method reduces $31.6\%$ of tokens averaged
across the evaluation datasets. The per-dataset distributions of reduced tokens,
including $\zeta > 1$, are shown in Supp.~Fig.~\ref{fig:dropped-flops-z}.
To evaluate the performance vs.\ speedup trade-off, we perform a hyperparameter
search for each baseline, matching its computational budget (in FLOPs)
to our method. In this setting, our approach achieves predominantly better 
performance and inference time than the other token reduction approaches. 
The results are presented in Tab.~\ref{tab:main-speedup} and visualized
in Fig.~\ref{fig:performance-inference}, which compares performance and throughput 
at the given computational budget.

\begin{figure}
    \centering
    \begin{subfigure}[b]{0.24\columnwidth}
        \centering
        \includegraphics[width=\textwidth]{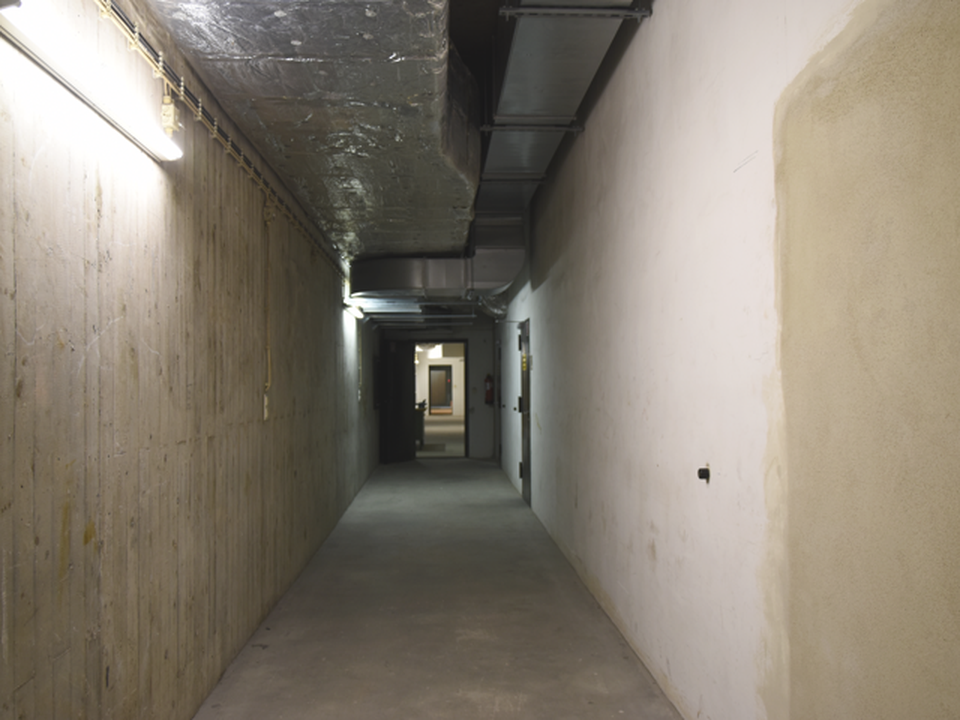}
        \includegraphics[width=\textwidth]{figures/reduction-examples/00019_00183_indoors_000_010_rgb.png}
        \includegraphics[width=\textwidth]{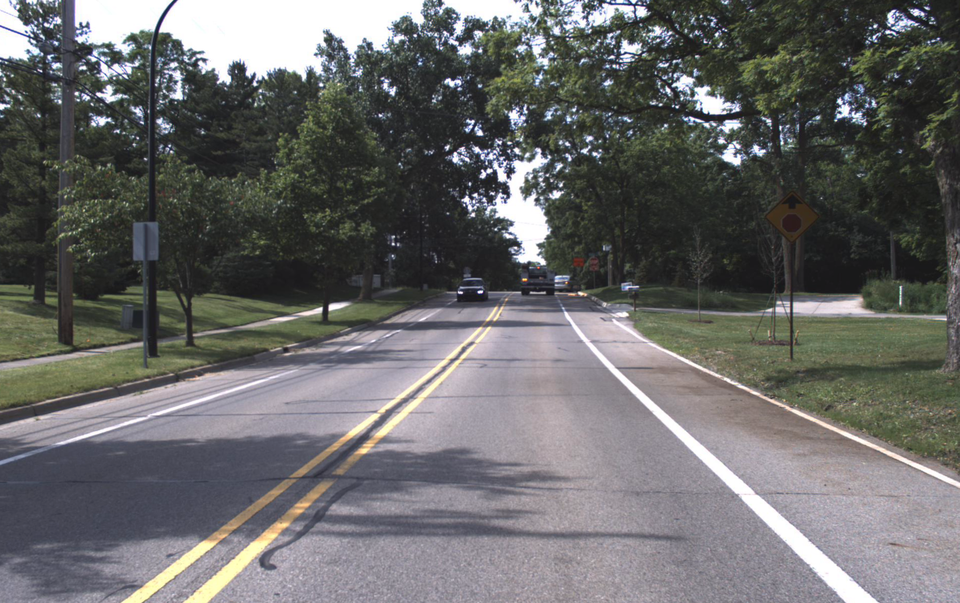}
        \caption{RGB}
        \label{fig:reduction-examples-rgb}
    \end{subfigure}
    \hfill
    \begin{subfigure}[b]{0.24\columnwidth}
        \centering
        \includegraphics[width=\textwidth]{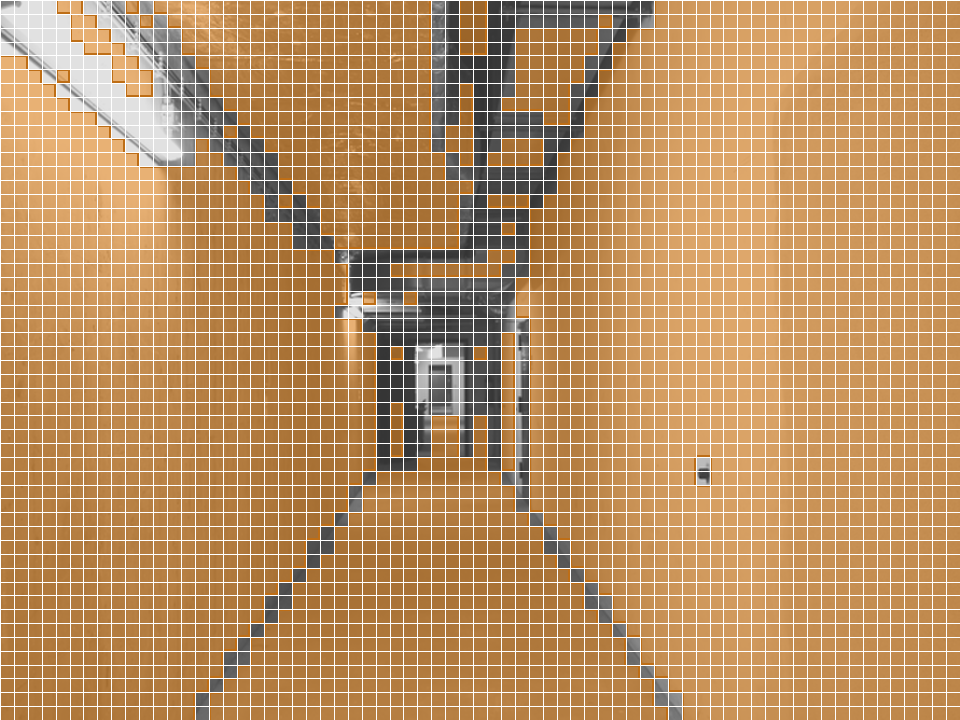}
        \includegraphics[width=\textwidth]{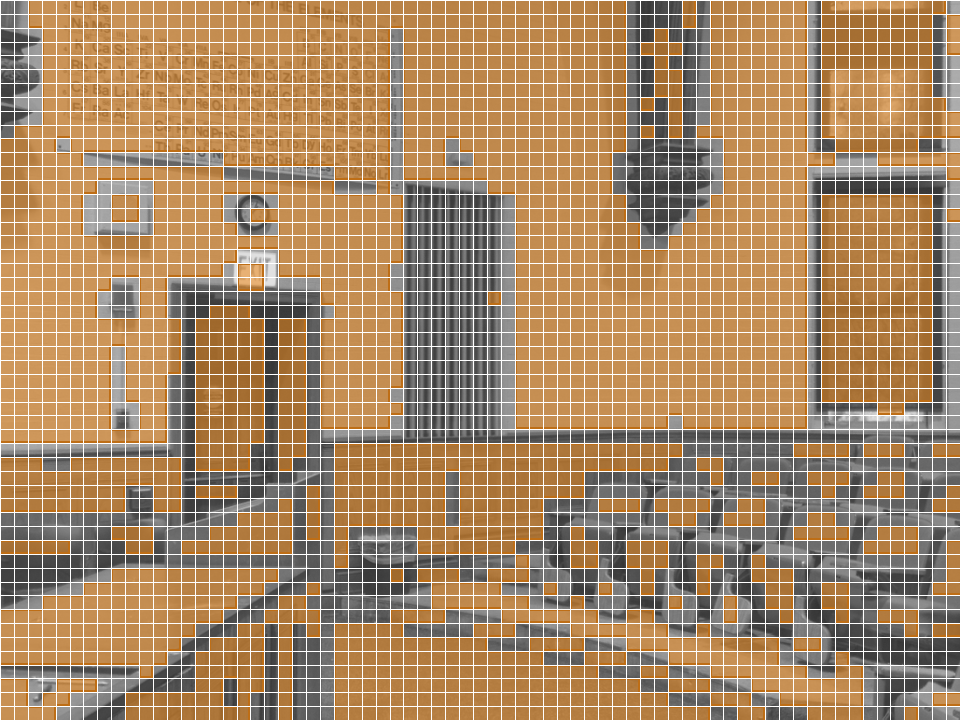}
        \includegraphics[width=\textwidth]{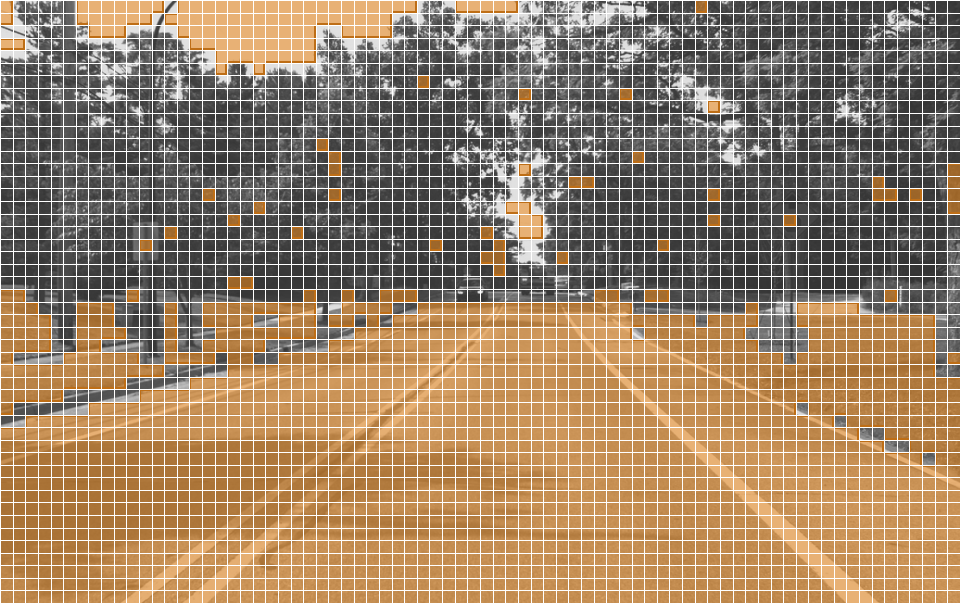}
        \caption{Pseudo-labels}
        \label{fig:reduction-examples-oracle}
    \end{subfigure}
    \hfill
    \begin{subfigure}[b]{0.24\columnwidth}
        \centering
        \includegraphics[width=\textwidth]{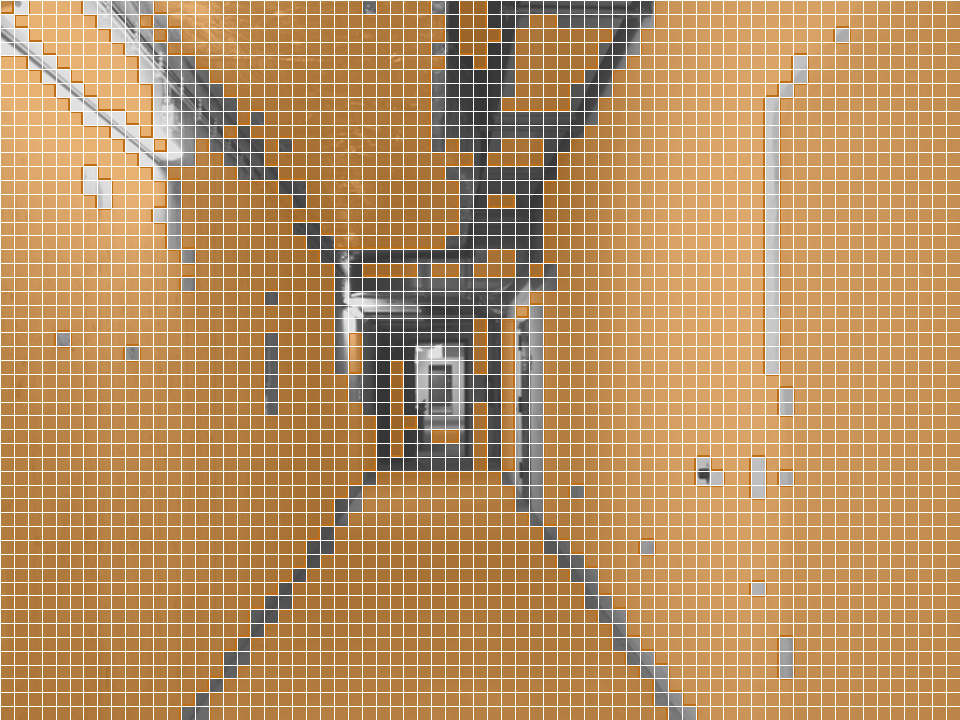}
        \includegraphics[width=\textwidth]{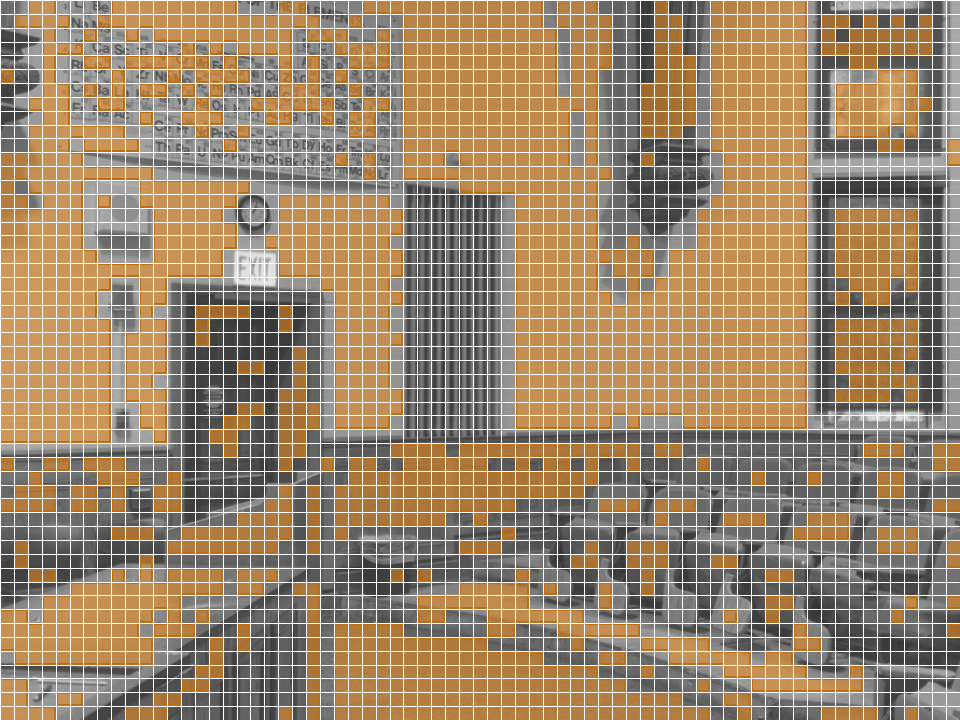}
        \includegraphics[width=\textwidth]{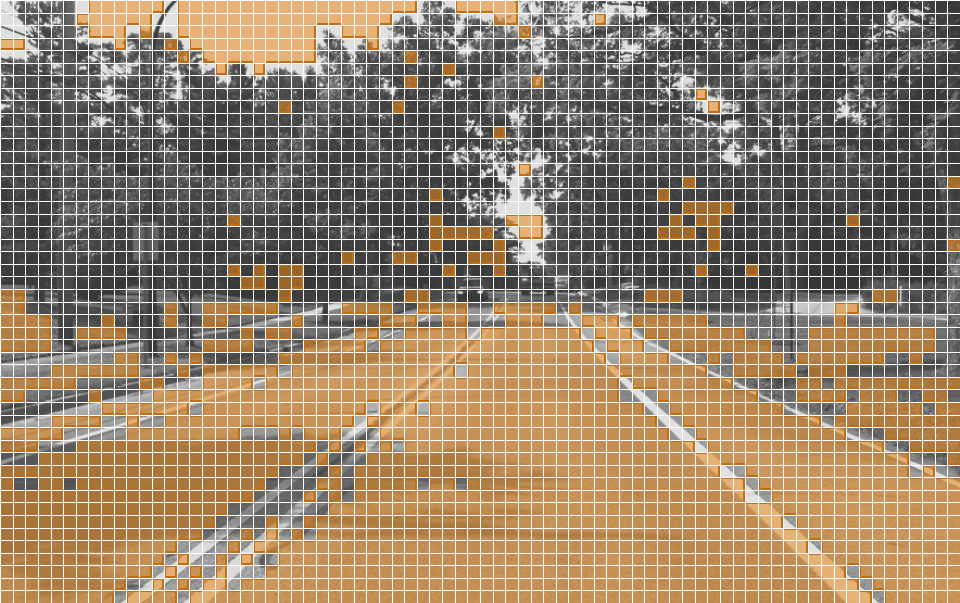}
        \caption{Classifier}
        \label{fig:reduction-examples-cls}
    \end{subfigure}
    \hfill
    \begin{subfigure}[b]{0.24\columnwidth}
        \centering
        \includegraphics[width=\textwidth]{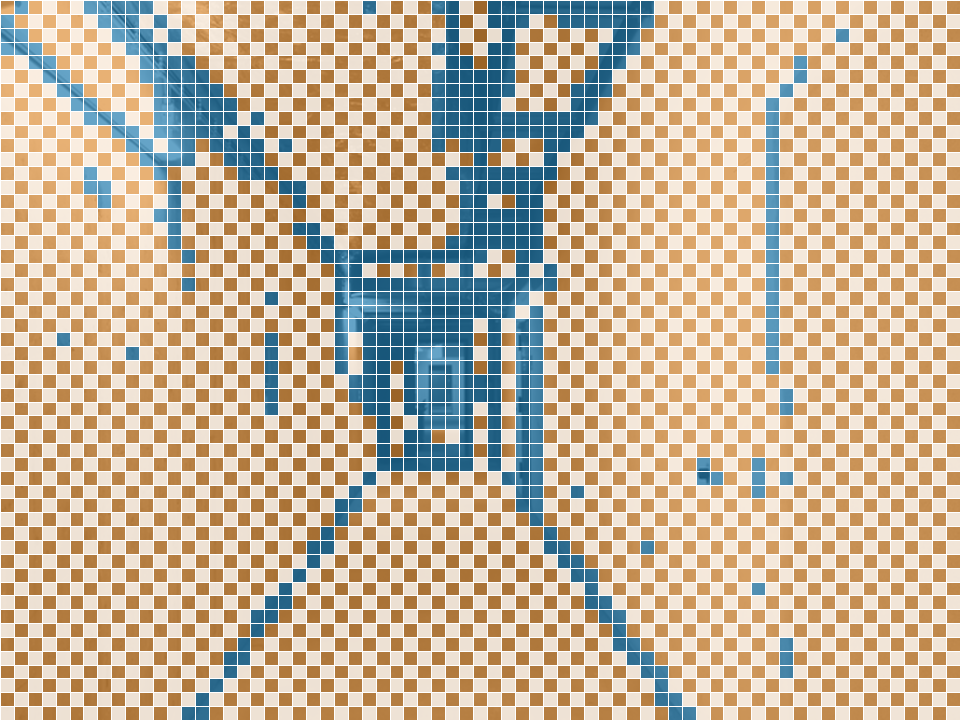}
        \includegraphics[width=\textwidth]{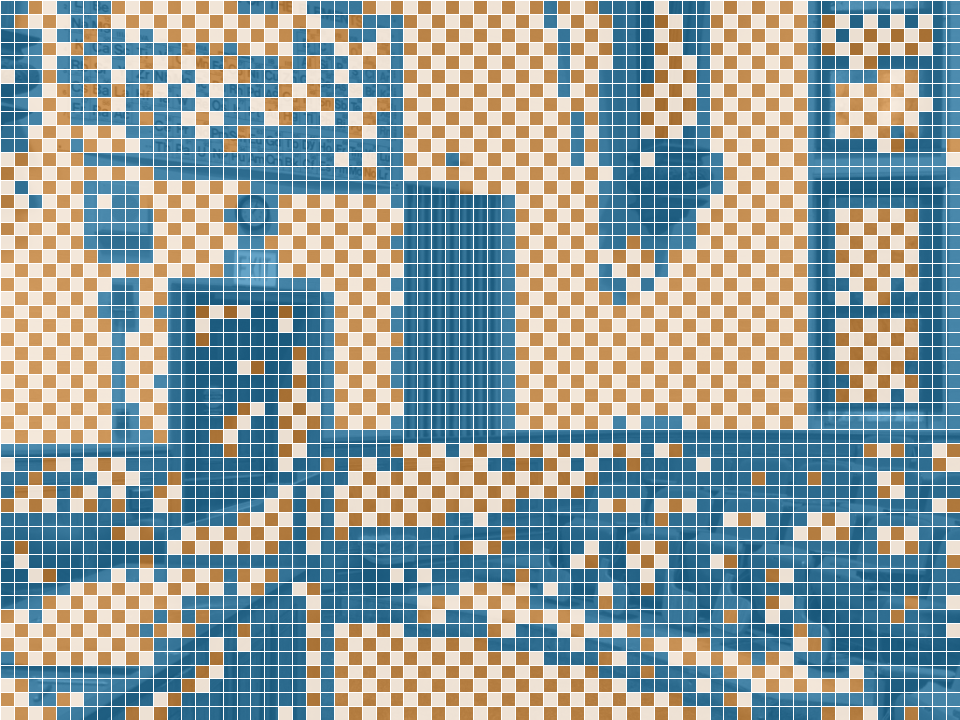}
        \includegraphics[width=\textwidth]{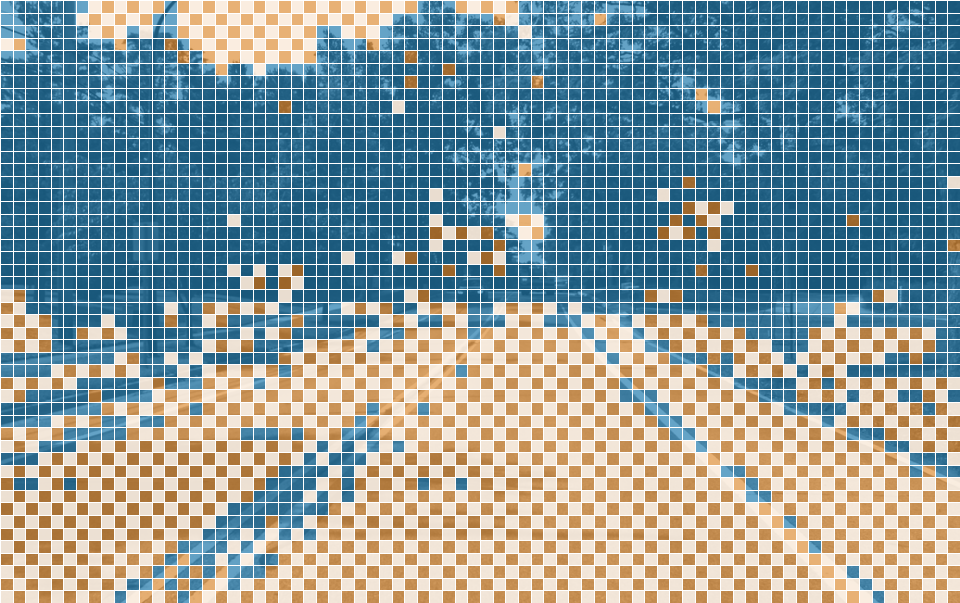}
        \caption{Reduction}
        \label{fig:reduction-examples-drop}
    \end{subfigure}
    \caption{\textbf{Qualitative results of token classification} for the given RGB images. 
    \textit{Keep} tokens are denoted in blue, \textit{skip} tokens in orange, and reduced
    \textit{skip} tokens in white. Examples are from IBims-1~\cite{ibims-dataset}, 
    DIODE~\cite{diode-dataset} and DDAD~\cite{ddad-dataset}.}
    \label{fig:reduction-examples}
\end{figure}

\noindent\textbf{Classifier vs.\ Pseudo-Labels.}
The role of the classifier is to mimic the pseudo-labels given the tokens at the 
reduction point $k$. At the same time, the classifier must be lightweight enough
not to add significant overhead. In Tabs.~\ref{tab:pseudolabels-vs-classifier}
and~\ref{tab:pseudolabels-vs-classifier-da3}, we compare the downstream performance of 
MoGe-2 and Depth Anything~3 with token reduction based on pseudo-labels and
on the trained classifier. Note that in Tab.~\ref{tab:pseudolabels-vs-classifier}, 
MoGe-2 plays the role of both the target model and the geometry model $G$. 
In Tab.~\ref{tab:pseudolabels-vs-classifier-da3} Depth Anything~3 is the target model, 
and the classifier is trained on pseudo-labels from a different geometry model, 
\ie MoGe-2 Large. Qualitative examples of the token classification are presented 
in Fig.~\ref{fig:reduction-examples} and quantitative results can be found in 
Supp.~Tab.~\ref{tab:classifier-performance}.

\begin{table}
\caption{
\textbf{Performance without token reduction vs.\ reduction based on pseudo-labels
and a trained classifier}. MoGe-2 Large is both the target model and the geometry model $G$.
}
\label{tab:pseudolabels-vs-classifier}
\resizebox{\columnwidth}{!}{%
\begin{tabular}{lcccccc}
\toprule
 & \multicolumn{2}{c}{Without Reduction} & \multicolumn{2}{c}{Pseudo-labels} & \multicolumn{2}{c}{Classifier} \\
\cmidrule(lr){2-3} \cmidrule(lr){4-5} \cmidrule(lr){6-7}
Dataset & AbsRel $\downarrow$ & $\delta_1$ $\uparrow$ & AbsRel $\downarrow$ & $\delta_1$ $\uparrow$ & AbsRel $\downarrow$ & $\delta_1$ $\uparrow$ \\
\midrule
DIODE   & 5.293  & 96.095 & 5.425  & 95.995 & 5.353  & 96.015 \\
KITTI   & 5.510  & 97.514 & 5.678  & 97.458 & 5.709  & 97.408 \\
DDAD    & 10.357 & 90.638 & 10.864 & 90.215 & 10.690 & 90.371 \\
IBims-1 & 2.792  & 98.757 & 2.915  & 98.720 & 2.947  & 98.738 \\
NYUv2   & 3.662  & 97.837 & 3.769  & 97.834 & 3.947  & 97.662 \\
\bottomrule
\end{tabular}
}
\end{table}
\begin{table}
\caption{
\textbf{MoGe-2 as the geometry model $G$ for Depth Anything~3.} 
We compare the performance of DA3 Giant without and with token reduction 
based on pseudo-labels and the classifier.
}
\label{tab:pseudolabels-vs-classifier-da3}
\resizebox{\columnwidth}{!}{%
\begin{tabular}{lcccccc}
\toprule
 & \multicolumn{2}{c}{Without Reduction} & \multicolumn{2}{c}{Pseudo-labels} & \multicolumn{2}{c}{Classifier} \\
\cmidrule(lr){2-3} \cmidrule(lr){4-5} \cmidrule(lr){6-7}
Dataset & AbsRel $\downarrow$ & $\delta_1$ $\uparrow$ & AbsRel $\downarrow$ & $\delta_1$ $\uparrow$ & AbsRel $\downarrow$ & $\delta_1$ $\uparrow$ \\
\midrule
DIODE   & 6.780  & 93.649 & 6.786  & 93.948 & 6.793  & 93.899 \\
KITTI   & 6.532  & 96.586 & 6.709  & 96.393 & 6.893  & 96.232 \\
DDAD    & 15.407 & 80.603 & 14.758 & 81.881 & 15.209 & 81.056 \\
IBims-1 & 3.112  & 98.238 & 3.199  & 98.250 & 3.215  & 98.274 \\
NYUv2   & 4.287  & 96.994 & 4.473  & 96.885 & 4.701  & 96.678 \\
\bottomrule
\end{tabular}
}
\end{table}

\begin{figure*}
    \centering
    \includegraphics[width=\textwidth]{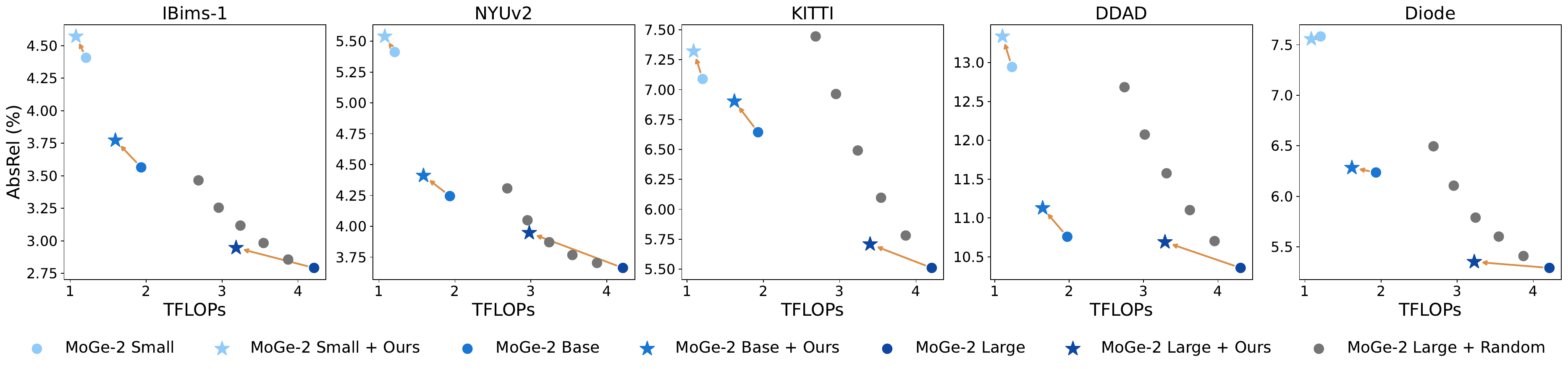}
    \caption{\textbf{Generalization across model sizes.} We show the absolute relative 
    error vs.\ TFLOPs for MoGe-2 Small, Base and Large. While our method stays applicable 
    for the smaller models, the performance vs.\ TFLOPs trade-off is best for the largest model. 
    Additionally, we demonstrate that random token dropping ($10\%$, $20\%$, $30\%$, $40\%$ and $50\%$)
    applied to MoGe-2 Large yields a worse trade-off.
    }
    \label{fig:flops-vs-absrel-sizes}
\end{figure*}

\noindent\textbf{Model Sizes.}
We apply our approach across the MoGe-2 model family, including the Base and 
Small variants, and present results in Fig.~\ref{fig:flops-vs-absrel-sizes}. 
We scale the reduction point $k = 3$ proportionally to the lower count of ViT blocks.

\subsection{Ablations}

\begin{figure}
    \centering
    \includegraphics[width=\columnwidth]{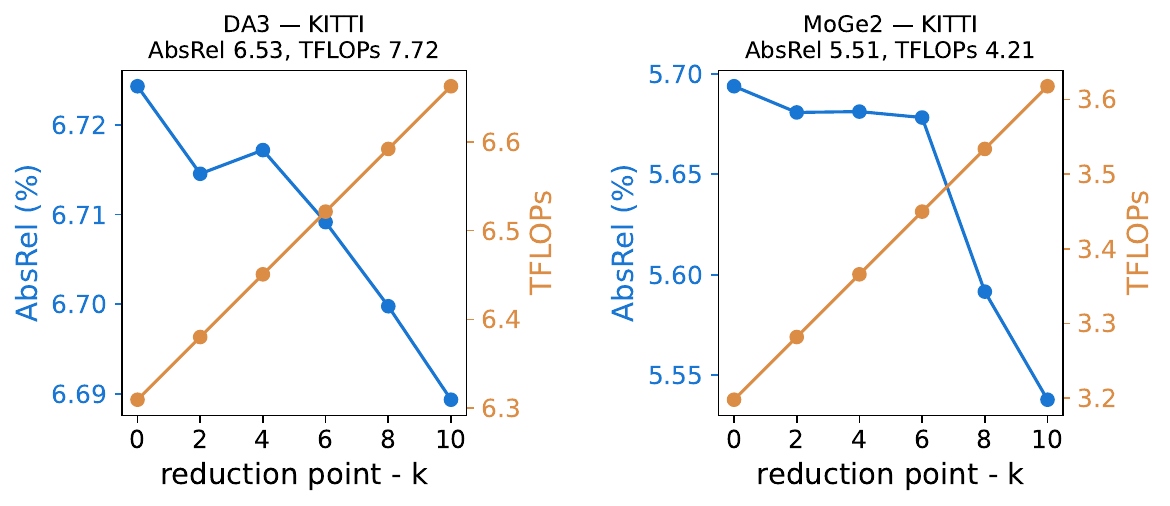}
    \caption{\textbf{Reduction point $k$} influences the trade-off between 
    performance and computational cost. The ablation was performed using pseudo-labels
    for MoGe-2 Large~\cite{moge2} and Depth Anything~3 Giant~\cite{depthanything3}
    on the KITTI~\cite{kitti-dataset} dataset. AbsRel and FLOPs values above the plots are for
    models without token reduction.}
    \label{fig:oracle-injection-points-small}
\end{figure}

\noindent\textbf{Reduction Point $k$} is a hyperparameter determining the 
trade-off between performance and speedup. The earlier the tokens are reduced, 
the larger the speedups, since more ViT blocks process the reduced token set. 
A later reduction point, on the other hand, provides the classifier 
with better features, allowing more accurate token classification. The influence 
of the reduction point is presented in Fig.~\ref{fig:oracle-injection-points-small},
where the token reduction is performed based on pseudo-labels instead of the trained
classifier. Addtional plots are available in the supplementary material.

\noindent\textbf{Dropping and Recovery.}
We compare our method with random token reduction as a baseline 
in Fig.~\ref{fig:flops-vs-absrel-sizes}. This strategy is applied 
only to MoGe-2 Large and randomly drops $10$--$50\%$ of all tokens.
Furthermore, we ablate additional reduction and recovery
strategies in Tab.~\ref{tab:random-droping-ablation}. The random strategy
serves as an irregular counterpart to our regular pattern;
both drop $50\%$ of the skip tokens.

\begin{table}
\centering
\caption{\textbf{Reduction and Recovery} of \textit{skip} tokens. In addition to
reduction by Eq.~\eqref{eq:dropping-pattern} and recovery by Eq.~\ref{eq:recovery}, 
we ablate additional strategies for MoGe-2 Large: \textit{random} reduction 
randomly drops $50\%$ of tokens (results averaged over three seeds); \textit{merge} 
reduction averages 5 tokens into 1 following the checkerboard pattern ($\zeta = 1$); 
\textit{copy} recovery copies the closest retained token above, below, to the left or to the right.
}
\label{tab:random-droping-ablation}
\resizebox{\columnwidth}{!}{%
\begin{tabular}{ll cc cc cc cc}
\toprule
& & \multicolumn{2}{c}{DIODE} & \multicolumn{2}{c}{KITTI} & \multicolumn{2}{c}{iBims-1} & \multicolumn{2}{c}{NYUv2} \\
\cmidrule(lr){3-4} \cmidrule(lr){5-6} \cmidrule(lr){7-8} \cmidrule(lr){9-10}
Reduction & Recovery
& AbsRel$\downarrow$ & $\delta_1$ $\uparrow$
& AbsRel$\downarrow$ & $\delta_1$ $\uparrow$
& AbsRel$\downarrow$ & $\delta_1$ $\uparrow$
& AbsRel$\downarrow$ & $\delta_1$ $\uparrow$ \\
\midrule
\rowcolor{gray!15}\textcolor{black!60}{$\times$} & \textcolor{black!60}{$\times$} %
& \textcolor{black!60}{5.293} & \textcolor{black!60}{96.096}
& \textcolor{black!60}{5.510} & \textcolor{black!60}{97.514}
& \textcolor{black!60}{2.792} & \textcolor{black!60}{98.757}
& \textcolor{black!60}{3.662} & \textcolor{black!60}{97.837} \\
Random & Copy %
& 5.410 & 95.980
& 5.740 & 97.347
& 2.988 & 98.681
& 4.009 & 97.521 \\
Random & Eq.~\ref{eq:recovery} %
& \underline{5.387} & \textbf{96.024}
& \textbf{5.657} & \underline{97.404}
& 2.961 & 98.734
& \underline{4.004} & \underline{97.603} \\
Merge & Eq.~\ref{eq:recovery} %
& 5.482 & 95.765
& 5.725 & 97.292
& \textbf{2.899} & \textbf{98.759}
& 4.336 & 97.228 \\
\rowcolor{blue!8}Eq.~\ref{eq:dropping-pattern} ($\zeta = 1$) & Eq.~\ref{eq:recovery} %
& \textbf{5.353} & \underline{96.013}
& \underline{5.709} & \textbf{97.408}
& \underline{2.947} & \underline{98.738}
& \textbf{3.948} & \textbf{97.663} \\
\bottomrule
\end{tabular}%
}
\end{table}

\section{Discussion}

We have demonstrated that our geometry-aware token reduction
approach achieves a competitive performance vs.\ speedup trade-off
compared to other token reduction methods (Tab.~\ref{tab:main-table}).
In the experiment with a matched computational budget across all
methods, we achieve the highest throughput on all five evaluation
datasets, while scoring the best relative error on two and the second
best on the remaining three datasets (Tab.~\ref{tab:main-speedup}).
We demonstrated that the core idea behind our method---token reduction
in planar and sky regions, followed by token recovery
using a weighted average---works with the pseudo-labels as well as
with the lightweight classifier trained to mimic them,
with only a small difference in performance
(\cref{tab:pseudolabels-vs-classifier}, \cref{tab:pseudolabels-vs-classifier-da3},
and \cref{fig:reduction-examples}).
We also show that selecting MoGe-2 Large as the geometry
model $G$ works not only for training the classifier for MoGe-2
itself, but also generalizes to other models, \eg Depth Anything~3.
In the future, other models could be explored as geometry models,
including segmentation models, which could provide sky masks.
While our method generalizes across model sizes
(Fig.~\ref{fig:flops-vs-absrel-sizes}), the performance vs.\ computation
trade-off is best for MoGe-2 Large. Additionally, we validate our
selection of tokens for reduction against a baseline that randomly drops
$10$--$50\%$ of the tokens (including both \textit{keep} and \textit{skip} tokens).
The ablation of additional reduction and recovery strategies
(Tab.~\ref{tab:random-droping-ablation}) shows that token reduction based
on the checkerboard pattern leads to better results than random reduction
of \textit{skip} tokens. Furthermore, the recovery based on
\cref{eq:recovery} achieves better results than merging or copying.
Our zero-shot evaluation shows that our approach preserves the zero-shot
capability of the depth estimators, which are used without modification.
Training is limited to the lightweight classifier.

\begin{figure*}
    \centering
    \begin{subfigure}[b]{0.32\textwidth}
        \includegraphics[width=\linewidth]{figures/examples-zetas/rgb/kitchen_07.png}
        \includegraphics[width=\linewidth]{figures/examples-zetas/rgb/lectureroom_04.png}
        \caption{RGB}
    \end{subfigure}
    \hfill
    \begin{subfigure}[b]{0.32\textwidth}
        \includegraphics[width=\linewidth]{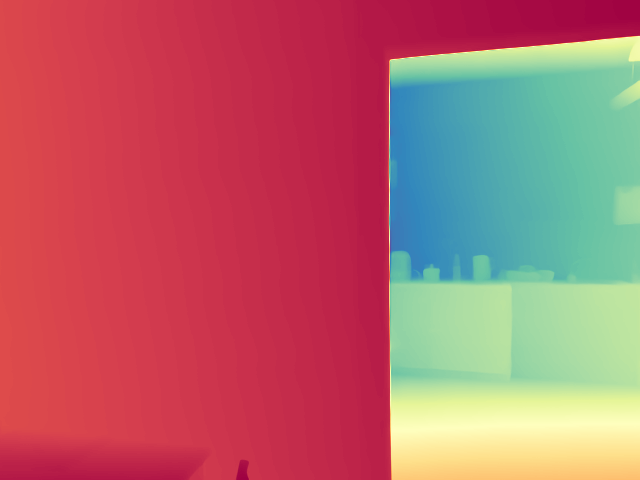}
        \includegraphics[width=\linewidth]{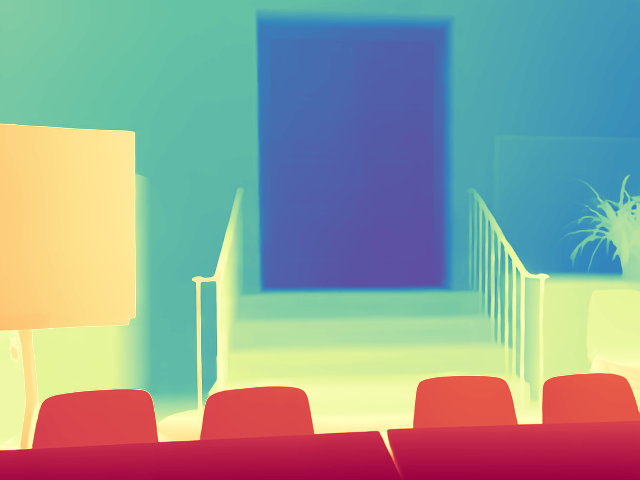}
        \caption{$\zeta = 1$}
    \end{subfigure}
    \hfill
    \begin{subfigure}[b]{0.32\textwidth}
        \includegraphics[width=\linewidth]{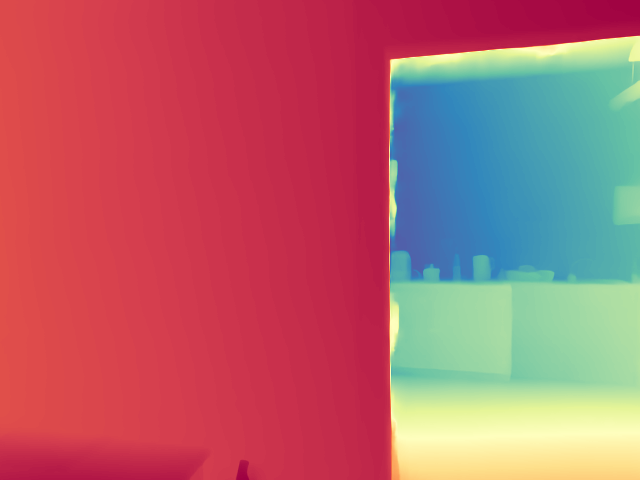}
        \includegraphics[width=\linewidth]{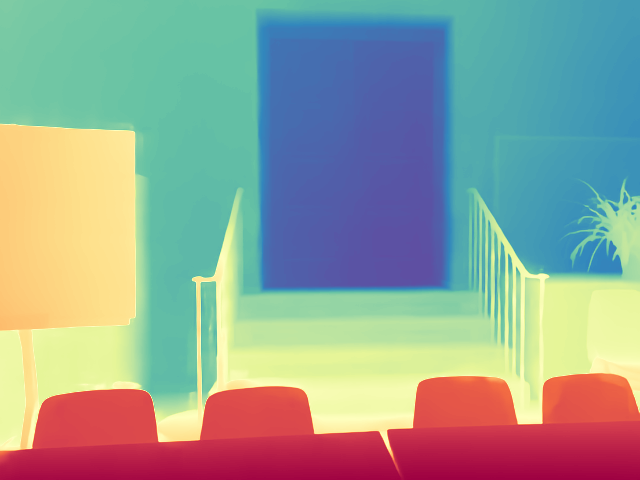}
        \caption{$\zeta = 3$}
    \end{subfigure}
    \caption{\textbf{Qualitative results for sparser token sampling.} 
    Sparser token sampling ($\zeta \in \{2, 3\}$) may occasionally lead to inaccuracies
    near the edges of planar regions. The example in the first row exhibits inaccuracies near the
    doorframe for $\zeta = 3$, while $\zeta = 1$ is not affected. Similarly, in the second
    row, the tops of the seats are affected.}
    \label{fig:examples-zetas}
\end{figure*}

\noindent\textbf{Limitations.}
The main limitation of our method is the limited number of tokens
reduced by the checkerboard pattern. While sparser sampling patterns
($\zeta > 1$) bring larger speedups, they also worsen the performance.
Additionally, sparser sampling patterns may occasionally lead to
artifacts near the edges of planar regions (see examples in Supp.~Fig.~\ref{fig:examples-zetas}).
We attribute this to our token
recovery approach, which assigns the largest weight to the closest
token, which in this case lies outside of the planar region. Since
with sparser token sampling the retained planar tokens may be
farther away, they cannot compensate for it. A straightforward mitigation
would be to retain \textit{skip} tokens that neighbor \textit{keep}
tokens. This would prevent the \textit{keep} tokens from participating in
the recovery of the dropped tokens. As a consequence, fewer tokens would
be reduced, resulting in slower inference.
Another limitation of our approach is rooted in its dynamic nature
and its dependency on the observed scene. Our approach is not suitable
for scenarios that require each frame to be processed with a constant
computational budget.

\noindent{\textbf{Conclusion.}}
We proposed a dynamic token reduction method specifically tailored
to monocular depth estimation and to the state-of-the-art estimators
MoGe-2 and Depth Anything~3, reducing their computation by 19\% and 36\%,
respectively, while largely preserving their performance.

\clearpage
{
    \small
    \bibliographystyle{ieeenat_fullname}
    \bibliography{main}

\begin{thebibliography}{77}
\providecommand{\natexlab}[1]{#1}
\providecommand{\url}[1]{\texttt{#1}}
\expandafter\ifx\csname urlstyle\endcsname\relax
  \providecommand{\doi}[1]{doi: #1}\else
  \providecommand{\doi}{doi: \begingroup \urlstyle{rm}\Url}\fi

\bibitem[Bolya and Hoffman(2023)]{tomesd}
Daniel Bolya and Judy Hoffman.
\newblock {Token Merging for Fast Stable Diffusion}.
\newblock In \emph{Proceedings of the IEEE/CVF Conference on Computer Vision and Pattern Recognition (CVPR) Workshops}, pages 4599--4603, 2023.

\bibitem[Bolya et~al.(2023)Bolya, Fu, Dai, Zhang, Feichtenhofer, and Hoffman]{tome}
Daniel Bolya, Cheng-Yang Fu, Xiaoliang Dai, Peizhao Zhang, Christoph Feichtenhofer, and Judy Hoffman.
\newblock Token merging: Your {ViT} but faster.
\newblock In \emph{International Conference on Learning Representations}, 2023.

\bibitem[Bonnaerens and Dambre(2023)]{ltmp}
Maxim Bonnaerens and Joni Dambre.
\newblock {Learned Thresholds Token Merging and Pruning for Vision Transformers}.
\newblock \emph{Transactions on Machine Learning Research}, 2023.

\bibitem[Cabon et~al.(2020)Cabon, Murray, and Humenberger]{vkitti2-dataset}
Yohann Cabon, Naila Murray, and Martin Humenberger.
\newblock Virtual kitti 2, 2020.

\bibitem[Chen et~al.(2026)Chen, Qiu, Li, Patrikar, and Scherer]{come}
Yutian Chen, Yuheng Qiu, Ruogu Li, Jay Patrikar, and Sebastian Scherer.
\newblock Co-me: Confidence guided token merging for visual geometric transformers.
\newblock In \emph{Proceedings of the IEEE/CVF Conference on Computer Vision and Pattern Recognition (CVPR)}, pages 14590--14599, 2026.

\bibitem[Choi et~al.(2026)Choi, Yang, Lim, Jeong, Zinke, Yu, and Kang]{spaq}
Jaemin Choi, Jincheol Yang, Nahyun Lim, Yun-Seong Jeong, Matti Zinke, Hyunwoo Yu, and Suk-Ju Kang.
\newblock {SPA-Q: Structure-Preserving Adaptive Post-Training Quantization for Monocular Depth Estimation}, 2026.

\bibitem[Dosovitskiy et~al.(2021)Dosovitskiy, Beyer, Kolesnikov, Weissenborn, Zhai, Unterthiner, Dehghani, Minderer, Heigold, Gelly, Uszkoreit, and Houlsby]{dosovitskiy2020image}
Alexey Dosovitskiy, Lucas Beyer, Alexander Kolesnikov, Dirk Weissenborn, Xiaohua Zhai, Thomas Unterthiner, Mostafa Dehghani, Matthias Minderer, Georg Heigold, Sylvain Gelly, Jakob Uszkoreit, and Neil Houlsby.
\newblock An image is worth 16x16 words: Transformers for image recognition at scale.
\newblock In \emph{International Conference on Learning Representations (ICLR)}, 2021.

\bibitem[Geiger et~al.(2013)Geiger, Lenz, Stiller, and Urtasun]{kitti-dataset}
Andreas Geiger, Philip Lenz, Christoph Stiller, and Raquel Urtasun.
\newblock {Vision} meets {Robotics}: {The} {{KITTI}} {Dataset}.
\newblock \emph{International Journal of Robotics Research (IJRR)}, 2013.

\bibitem[Guizilini et~al.(2020)Guizilini, Ambrus, Pillai, Raventos, and Gaidon]{ddad-dataset}
Vitor Guizilini, Rares Ambrus, Sudeep Pillai, Allan Raventos, and Adrien Gaidon.
\newblock {{3D}} {Packing} for {Self}-{Supervised} {Monocular} {Depth} {Estimation}.
\newblock In \emph{IEEE Conference on Computer Vision and Pattern Recognition (CVPR)}, 2020.

\bibitem[Haurum et~al.(2023)Haurum, Escalera, Taylor, and Moeslund]{haurum2023tokens}
Joakim~Bruslund Haurum, Sergio Escalera, Graham~W Taylor, and Thomas~B Moeslund.
\newblock Which tokens to use? investigating token reduction in vision transformers.
\newblock In \emph{2023 IEEE/CVF international conference on computer vision workshops (ICCVW)}, pages 773--783. IEEE, 2023.

\bibitem[Huang et~al.(2026)Huang, Wu, Huang, Liu, and Bai]{turbovggt}
David Huang, Guile Wu, Chengjie Huang, Bingbing Liu, and Dongfeng Bai.
\newblock {TurboVGGT: Fast Visual Geometry Reconstruction with Adaptive Alternating Attention}, 2026.

\bibitem[Huang et~al.(2025)Huang, Chai, Chen, Yang, and Hwang]{tosa}
Hsiang-Wei Huang, Wenhao Chai, Kuang-Ming Chen, Cheng-Yen Yang, and Jenq-Neng Hwang.
\newblock {ToSA: Token Merging with Spatial Awareness}.
\newblock In \emph{IEEE/RSJ International Conference on Intelligent Robots and Systems (IROS)}, 2025.

\bibitem[Huo and Li(2026)]{mame}
Simin Huo and Ning Li.
\newblock {MaMe: Matrix-Based Token Merging}.
\newblock In \emph{Proceedings of the IEEE/CVF Conference on Computer Vision and Pattern Recognition (CVPR) Findings}, pages 2863--2872, 2026.

\bibitem[Jampani et~al.(2018)Jampani, Sun, Liu, Yang, and Kautz]{superpixelsamplingnet}
Varun Jampani, Deqing Sun, Ming-Yu Liu, Ming-Hsuan Yang, and Jan Kautz.
\newblock Superpixel sampling networks.
\newblock In \emph{Computer Vision -- ECCV 2018}, pages 363--380, Cham, 2018. Springer International Publishing.

\bibitem[Ke et~al.(2024)Ke, Obukhov, Huang, Metzger, Daudt, and Schindler]{Ke_2024_CVPR}
Bingxin Ke, Anton Obukhov, Shengyu Huang, Nando Metzger, Rodrigo~Caye Daudt, and Konrad Schindler.
\newblock Repurposing diffusion-based image generators for monocular depth estimation.
\newblock In \emph{Proceedings of the IEEE/CVF Conference on Computer Vision and Pattern Recognition (CVPR)}, pages 9492--9502, 2024.

\bibitem[Keetha et~al.(2026)Keetha, M\"uller, Sch\"onberger, Porzi, Zhang, Fischer, Knapitsch, Zauss, Weber, Antunes, Luiten, Lopez-Antequera, Bul\`o, Richardt, Ramanan, Scherer, and Kontschieder]{mapanything}
Nikhil Keetha, Norman M\"uller, Johannes Sch\"onberger, Lorenzo Porzi, Yuchen Zhang, Tobias Fischer, Arno Knapitsch, Duncan Zauss, Ethan Weber, Nelson Antunes, Jonathon Luiten, Manuel Lopez-Antequera, Samuel~Rota Bul\`o, Christian Richardt, Deva Ramanan, Sebastian Scherer, and Peter Kontschieder.
\newblock {MapAnything: Universal Feed-Forward Metric 3D Reconstruction}.
\newblock In \emph{International Conference on 3D Vision (3DV)}. IEEE, 2026.

\bibitem[Kienzle et~al.(2024)Kienzle, Kantonis, Schön, and Lienhart]{segformerpp}
Daniel Kienzle, Marco Kantonis, Robin Schön, and Rainer Lienhart.
\newblock {Segformer++: Efficient Token-Merging Strategies for High-Resolution Semantic Segmentation}.
\newblock In \emph{2024 IEEE 7th International Conference on Multimedia Information Processing and Retrieval (MIPR)}, pages 75--81, 2024.

\bibitem[Koch et~al.(2018)Koch, Liebel, Fraundorfer, and Korner]{ibims-dataset}
Tobias Koch, Lukas Liebel, Friedrich Fraundorfer, and Marco Korner.
\newblock {Evaluation} of {{CNN}}-based {Single}-{Image} {Depth} {Estimation} {Methods}.
\newblock In \emph{Proceedings of the European Conference on Computer Vision (ECCV) Workshops}, 2018.

\bibitem[Kong et~al.(2026)Kong, Li, Wang, Xu, Yao, Xiang, and Yang]{kong2026moge}
Lingyu Kong, Ruicheng Li, Ruicheng Wang, Sicheng Xu, Chengtang Yao, Jianfeng Xiang, and Jiaolong Yang.
\newblock Moge-3: Fine-detail monocular geometry estimation with self-guided sparse volumetric refinement.
\newblock \emph{arXiv e-prints}, pages arXiv--2607, 2026.

\bibitem[Lei et~al.(2026)Lei, Wang, and Lee]{core}
Jingyu Lei, Gaoang Wang, and Der-Horng Lee.
\newblock {CORE: Compact Object-centric REpresentations as a New Paradigm for Token Merging in LVLMs}.
\newblock In \emph{Proceedings of the IEEE/CVF Conference on Computer Vision and Pattern Recognition (CVPR)}, pages 39593--39605, 2026.

\bibitem[Li et~al.(2026{\natexlab{a}})Li, Qi, Wang, Peng, Wang, Guo, He, and Yang]{pacevggt}
Haotang Li, Zhenyu Qi, Shaohan~Henry Wang, Kebin Peng, Zi Wang, Qing Guo, Sen He, and Huanrui Yang.
\newblock {PaceVGGT: Pre-Alternating-Attention Token Pruning for Visual Geometry Transformers}, 2026{\natexlab{a}}.

\bibitem[Li et~al.(2023)Li, Wang, ZHANG, Shi, Jiang, Li, Dai, Xiong, and Tian]{ailurus}
Jin Li, Yaoming Wang, XIAOPENG ZHANG, Bowen Shi, Dongsheng Jiang, Chenglin Li, Wenrui Dai, Hongkai Xiong, and Qi Tian.
\newblock {AiluRus: A Scalable ViT Framework for Dense Prediction}.
\newblock In \emph{Advances in Neural Information Processing Systems}, pages 30979--30996. Curran Associates, Inc., 2023.

\bibitem[Li et~al.(2026{\natexlab{b}})Li, Ma, Ding, and Zhu]{depthcache}
Yuquan Li, Lianjie Ma, Han Ding, and Lijun Zhu.
\newblock {DepthCache: Depth-Guided Training-Free Visual Token Merging for Vision-Language-Action Model Inference}, 2026{\natexlab{b}}.

\bibitem[Liang et~al.(2022{\natexlab{a}})Liang, Yuan, Ding, Luo, Lin, Jia, Zhang, Zhang, and Hu]{expedit-22}
Weicong Liang, Yuhui Yuan, Henghui Ding, Xiao Luo, Weihong Lin, Ding Jia, Zheng Zhang, Chao Zhang, and Han Hu.
\newblock Expediting large-scale vision transformer for dense prediction without fine-tuning.
\newblock \emph{Advances in Neural Information Processing Systems}, 35:\penalty0 35462--35477, 2022{\natexlab{a}}.

\bibitem[Liang et~al.(2022{\natexlab{b}})Liang, Ge, Tong, Song, Wang, and Xie]{evit}
Youwei Liang, Chongjian Ge, Zhan Tong, Yibing Song, Jue Wang, and Pengtao Xie.
\newblock {Not All Patches are What You Need: Expediting Vision Transformers via Token Reorganizations}.
\newblock In \emph{International Conference on Learning Representations}, 2022{\natexlab{b}}.

\bibitem[Lin et~al.(2026)Lin, Chen, Liew, Chen, Li, Zhao, Peng, Guo, Zhou, Shi, Feng, and Kang]{depthanything3}
Haotong Lin, Sili Chen, Jun~Hao Liew, Donny~Y. Chen, Zhenyu Li, Yang Zhao, Sida Peng, Hengkai Guo, Xiaowei Zhou, Guang Shi, Jiashi Feng, and Bingyi Kang.
\newblock {Depth Anything 3: Recovering the Visual Space from Any Views}.
\newblock In \emph{International Conference on Learning Representations}, pages 141261--141285, 2026.

\bibitem[Liu et~al.(2022)Liu, Yang, Tu, Li, and Xu]{9714269}
Siping Liu, Laurence~Tianruo Yang, Xiaohan Tu, Renfa Li, and Cheng Xu.
\newblock Lightweight monocular depth estimation on edge devices.
\newblock \emph{IEEE Internet of Things Journal}, 9\penalty0 (17):\penalty0 16168--16180, 2022.

\bibitem[Liu et~al.(2024)Liu, Gehrig, Messikommer, Cannici, and Scaramuzza]{revisiting-pruning}
Yifei Liu, Mathias Gehrig, Nico Messikommer, Marco Cannici, and Davide Scaramuzza.
\newblock {Revisiting Token Pruning for Object Detection and Instance Segmentation}.
\newblock In \emph{Proceedings of the IEEE/CVF Winter Conference on Applications of Computer Vision (WACV)}, pages 2658--2668, 2024.

\bibitem[Lu et~al.(2023)Lu, de~Geus, and Dubbelman]{Lu_2023_CVPR}
Chenyang Lu, Daan de Geus, and Gijs Dubbelman.
\newblock {Content-Aware Token Sharing for Efficient Semantic Segmentation With Vision Transformers}.
\newblock In \emph{Proceedings of the IEEE/CVF Conference on Computer Vision and Pattern Recognition (CVPR)}, pages 23631--23640, 2023.

\bibitem[Lu et~al.(2026)Lu, Chen, Hsu, Jhong, Cheng, and Chen]{ovggt}
Si-Yu Lu, Po-Ting Chen, Hui-Che Hsu, Sin-Ye Jhong, Wen-Huang Cheng, and Yung-Yao Chen.
\newblock {OVGGT: O(1) Constant-Cost Streaming Visual Geometry Transformer}, 2026.
\newblock Accepted to ECCV 2026.

\bibitem[Mao et~al.(2025)Mao, Shen, Guo, Yao, Hua, and Shen]{prune-and-merge}
Junzhu Mao, Yang Shen, Jinyang Guo, Yazhou Yao, Xiansheng Hua, and Hengtao Shen.
\newblock {Prune and Merge: Efficient Token Compression for Vision Transformer With Spatial Information Preserved}.
\newblock \emph{IEEE Transactions on Multimedia}, 27:\penalty0 4670--4683, 2025.

\bibitem[Marin et~al.(2023)Marin, Chang, Ranjan, Prabhu, Rastegari, and Tuzel]{tokenpooling}
Dmitrii Marin, Jen-Hao~Rick Chang, Anurag Ranjan, Anish Prabhu, Mohammad Rastegari, and Oncel Tuzel.
\newblock {Token Pooling in Vision Transformers for Image Classification}.
\newblock In \emph{Proceedings of the IEEE/CVF Winter Conference on Applications of Computer Vision (WACV)}, pages 12--21, 2023.

\bibitem[Montello et~al.(2026{\natexlab{a}})Montello, G{\"u}ldenring, and Nalpantidis]{clustvit}
Fabio Montello, Ronja G{\"u}ldenring, and Lazaros Nalpantidis.
\newblock Clustvit: Clustering-based token merging for semantic segmentation.
\newblock In \emph{2026 IEEE International Conference on Robotics and Automation (ICRA)}, pages 12707--12714. IEEE, 2026{\natexlab{a}}.

\bibitem[Montello et~al.(2026{\natexlab{b}})Montello, G{\"u}ldenring, Scardapane, and Nalpantidis]{montello2026survey}
Fabio Montello, Ronja G{\"u}ldenring, Simone Scardapane, and Lazaros Nalpantidis.
\newblock A survey on dynamic neural networks: From computer vision to multi-modal sensor fusion.
\newblock \emph{Image and Vision Computing}, page 105980, 2026{\natexlab{b}}.

\bibitem[Nathan~Silberman and Fergus(2012)]{nyuv2-dataset}
Pushmeet~Kohli Nathan~Silberman, Derek~Hoiem and Rob Fergus.
\newblock {Indoor} {Segmentation} and {Support} {Inference} from {{RGBD}} {Images}.
\newblock In \emph{ECCV}, 2012.

\bibitem[Norouzi et~al.(2024)Norouzi, Orlova, de~Geus, and Dubbelman]{algm}
Narges Norouzi, Svetlana Orlova, Daan de Geus, and Gijs Dubbelman.
\newblock {ALGM: Adaptive Local-then-Global Token Merging for Efficient Semantic Segmentation with Plain Vision Transformers}.
\newblock In \emph{Proceedings of the IEEE/CVF Conference on Computer Vision and Pattern Recognition (CVPR)}, pages 15773--15782, 2024.

\bibitem[Pan et~al.(2026)Pan, Yang, and Wang]{merge3d}
Tianbo Pan, Xingyi Yang, and Xinchao Wang.
\newblock {Merge3D: Efficient 3D Multimodal LLMs via Joint 2D-3D Token Merging}.
\newblock In \emph{Proceedings of the IEEE/CVF Conference on Computer Vision and Pattern Recognition (CVPR)}, pages 31066--31077, 2026.

\bibitem[Pavlovic et~al.(2026)Pavlovic, Wandel, Obukhov, Bartolomei, Davydov, Tosi, Poggi, S{\"u}sstrunk, and Dai]{pavlovic2026marigoldv2}
Igor Pavlovic, Thiemo Wandel, Anton Obukhov, Luca Bartolomei, Andrey Davydov, Fabio Tosi, Matteo Poggi, Sabine S{\"u}sstrunk, and Dengxin Dai.
\newblock Marigold v2: Revisiting diffusion transformers for monocular depth estimation.
\newblock \emph{ACM Trans. Graph.}, 45\penalty0 (6), 2026.

\bibitem[Piccinelli et~al.(2024)Piccinelli, Yang, Sakaridis, Segu, Li, Gool, and Yu]{unidepth}
Luigi Piccinelli, Yung-Hsu Yang, Christos Sakaridis, Mattia Segu, Siyuan Li, Luc~Van Gool, and Fisher Yu.
\newblock {UniDepth: Universal Monocular Metric Depth Estimation}.
\newblock In \emph{2024 IEEE/CVF Conference on Computer Vision and Pattern Recognition (CVPR)}, pages 10106--10116, 2024.

\bibitem[Piccinelli et~al.(2026)Piccinelli, Sakaridis, Yang, Segu, Li, Abbeloos, and Van~Gool]{unidepth2}
Luigi Piccinelli, Christos Sakaridis, Yung-Hsu Yang, Mattia Segu, Siyuan Li, Wim Abbeloos, and Luc Van~Gool.
\newblock {UniDepthV2: Universal Monocular Metric Depth Estimation Made Simpler}.
\newblock \emph{IEEE Transactions on Pattern Analysis and Machine Intelligence}, 48\penalty0 (3):\penalty0 2354--2367, 2026.

\bibitem[Rajapaksha et~al.(2024)Rajapaksha, Sohel, Laga, Diepeveen, and Bennamoun]{rajapaksha2024deep}
Uchitha Rajapaksha, Ferdous Sohel, Hamid Laga, Dean Diepeveen, and Mohammed Bennamoun.
\newblock Deep learning-based depth estimation methods from monocular image and videos: A comprehensive survey.
\newblock \emph{ACM computing surveys}, 56\penalty0 (12):\penalty0 1--51, 2024.

\bibitem[Ranftl et~al.(2021)Ranftl, Bochkovskiy, and Koltun]{dpt}
René Ranftl, Alexey Bochkovskiy, and Vladlen Koltun.
\newblock Vision transformers for dense prediction.
\newblock In \emph{2021 IEEE/CVF International Conference on Computer Vision (ICCV)}, pages 12159--12168, 2021.

\bibitem[Rav\'e et~al.(2026)Rav\'e, Rasti, and Rousseau]{mpm}
Simon Rav\'e, Pejman Rasti, and David Rousseau.
\newblock {MPM: Mutual Pair Merging for Efficient Vision Transformers}.
\newblock In \emph{Proceedings of the IEEE/CVF Conference on Computer Vision and Pattern Recognition (CVPR) Findings}, pages 2998--3008, 2026.

\bibitem[Roberts et~al.(2021)Roberts, Ramapuram, Ranjan, Kumar, Bautista, Paczan, Webb, and Susskind]{hypersim-dataset}
Mike Roberts, Jason Ramapuram, Anurag Ranjan, Atulit Kumar, Miguel~Angel Bautista, Nathan Paczan, Russ Webb, and Joshua~M. Susskind.
\newblock Hypersim: A photorealistic synthetic dataset for holistic indoor scene understanding.
\newblock In \emph{Proceedings of the IEEE/CVF International Conference on Computer Vision (ICCV)}, pages 10912--10922, 2021.

\bibitem[Rombach et~al.(2021)Rombach, Blattmann, Lorenz, Esser, and Ommer]{rombach2021highresolution}
Robin Rombach, Andreas Blattmann, Dominik Lorenz, Patrick Esser, and Björn Ommer.
\newblock High-resolution image synthesis with latent diffusion models, 2021.

\bibitem[Ryoo et~al.(2021)Ryoo, Piergiovanni, Arnab, Dehghani, and Angelova]{tokenlearner}
Michael~S. Ryoo, AJ Piergiovanni, Anurag Arnab, Mostafa Dehghani, and Anelia Angelova.
\newblock {TokenLearner: Adaptive Space-Time Tokenization for Videos}.
\newblock In \emph{Advances in Neural Information Processing Systems}, pages 12786--12797, 2021.

\bibitem[Shen et~al.(2025{\natexlab{a}})Shen, Ma, Liu, Yang, Ding, Wang, Ding, Niu, Wang, Zhao, Lin, and Gu]{quartdepth}
Xuan Shen, Weize Ma, Jing Liu, Changdi Yang, Rui Ding, Quanyi Wang, Henghui Ding, Wei Niu, Yanzhi Wang, Pu Zhao, Jun Lin, and Jiuxiang Gu.
\newblock {QuartDepth: Post-Training Quantization for Real-Time Depth Estimation on the Edge}.
\newblock In \emph{2025 IEEE/CVF Conference on Computer Vision and Pattern Recognition (CVPR)}, pages 11448--11460, 2025{\natexlab{a}}.

\bibitem[Shen et~al.(2025{\natexlab{b}})Shen, Zhang, Qu, Zheng, Ji, Zhang, and Cao]{fastvggt}
You Shen, Zhipeng Zhang, Yansong Qu, Xiawu Zheng, Jiayi Ji, Shengchuan Zhang, and Liujuan Cao.
\newblock {FastVGGT: Training-Free Acceleration of Visual Geometry Transformer}, 2025{\natexlab{b}}.

\bibitem[Shu et~al.(2025)Shu, Lin, Xie, Yin, Li, Pu, Li, Yao, Cao, Guo, and Long]{litevggt}
Zhijian Shu, Cheng Lin, Tao Xie, Wei Yin, Ben Li, Zhiyuan Pu, Weize Li, Yao Yao, Xun Cao, Xiaoyang Guo, and Xiao-Xiao Long.
\newblock {LiteVGGT: Boosting Vanilla VGGT via Geometry-aware Cached Token Merging}, 2025.

\bibitem[Su et~al.(2024)Su, Fei, and Luo]{tokenadapter}
Diwei Su, Cheng Fei, and Jianxu Luo.
\newblock {Removing Rows and Columns of Tokens in Vision Transformer Enables Faster Dense Prediction Without Retraining}.
\newblock In \emph{Computer Vision -- ECCV 2024}. Springer Nature Switzerland, 2024.

\bibitem[Tang et~al.(2026)Tang, Fu, Gao, Li, Wu, Zhang, Ma, and Zhang]{spark3r}
Zecheng Tang, Jiaye Fu, Qiankun Gao, Haijie Li, Yanmin Wu, Jiaqi Zhang, Siwei Ma, and Jian Zhang.
\newblock {Spark3R: Asymmetric Token Reduction Makes Fast Feed-Forward 3D Reconstruction}, 2026.

\bibitem[Tosi et~al.(2026)Tosi, Bartolomei, Poggi, and Mattoccia]{tosi2026zipdepth}
Fabio Tosi, Luca Bartolomei, Matteo Poggi, and Stefano Mattoccia.
\newblock Zipdepth: Bringing lightweight zero-shot monocular depth anywhere, on any device.
\newblock In \emph{European Conference on Computer Vision}, pages 668--690. Springer, 2026.

\bibitem[Tu et~al.(2021)Tu, Xu, Liu, Li, Xie, Huang, and Yang]{9184259}
Xiaohan Tu, Cheng Xu, Siping Liu, Renfa Li, Guoqi Xie, Jing Huang, and Laurence~Tianruo Yang.
\newblock {Efficient Monocular Depth Estimation for Edge Devices in Internet of Things}.
\newblock \emph{IEEE Transactions on Industrial Informatics}, 17\penalty0 (4):\penalty0 2821--2832, 2021.

\bibitem[Vasiljevic et~al.(2019)Vasiljevic, Kolkin, Zhang, Luo, Wang, Dai, Daniele, Mostajabi, Basart, Walter, and Shakhnarovich]{diode-dataset}
Igor Vasiljevic, Nick Kolkin, Shanyi Zhang, Ruotian Luo, Haochen Wang, Falcon~Z. Dai, Andrea~F. Daniele, Mohammadreza Mostajabi, Steven Basart, Matthew~R. Walter, and Gregory Shakhnarovich.
\newblock {DIODE}: {A} {D}ense {I}ndoor and {O}utdoor {DE}pth {D}ataset.
\newblock \emph{CoRR}, abs/1908.00463, 2019.

\bibitem[Vaswani et~al.(2017)Vaswani, Shazeer, Parmar, Uszkoreit, Jones, Gomez, Kaiser, and Polosukhin]{vaswani2017attention}
Ashish Vaswani, Noam Shazeer, Niki Parmar, Jakob Uszkoreit, Llion Jones, Aidan~N Gomez, {\L}ukasz Kaiser, and Illia Polosukhin.
\newblock Attention is all you need.
\newblock \emph{Advances in neural information processing systems}, 30, 2017.

\bibitem[Wang et~al.(2025{\natexlab{a}})Wang, Chen, Karaev, Vedaldi, Rupprecht, and Novotny]{vggt}
Jianyuan Wang, Minghao Chen, Nikita Karaev, Andrea Vedaldi, Christian Rupprecht, and David Novotny.
\newblock Vggt: Visual geometry grounded transformer.
\newblock In \emph{Proceedings of the IEEE/CVF Conference on Computer Vision and Pattern Recognition}, 2025{\natexlab{a}}.

\bibitem[Wang et~al.(2026{\natexlab{a}})Wang, Chen, Zhang, Karaev, Sch{\"o}nberger, Labatut, Bojanowski, Novotny, Vedaldi, and Rupprecht]{vggt-omega}
Jianyuan Wang, Minghao Chen, Shangzhan Zhang, Nikita Karaev, Johannes Sch{\"o}nberger, Patrick Labatut, Piotr Bojanowski, David Novotny, Andrea Vedaldi, and Christian Rupprecht.
\newblock {VGGT-$\Omega$}.
\newblock In \emph{Proceedings of the IEEE/CVF Conference on Computer Vision and Pattern Recognition (CVPR)}, 2026{\natexlab{a}}.

\bibitem[Wang et~al.(2025{\natexlab{b}})Wang, Xu, Dai, Xiang, Deng, Tong, and Yang]{wang2025moge}
Ruicheng Wang, Sicheng Xu, Cassie Dai, Jianfeng Xiang, Yu Deng, Xin Tong, and Jiaolong Yang.
\newblock Moge: Unlocking accurate monocular geometry estimation for open-domain images with optimal training supervision.
\newblock In \emph{2025 IEEE/CVF Conference on Computer Vision and Pattern Recognition (CVPR)}, pages 5261--5271. IEEE, 2025{\natexlab{b}}.

\bibitem[Wang et~al.(2025{\natexlab{c}})Wang, Xu, Dong, Deng, Xiang, Lv, Sun, Tong, and Yang]{moge2}
Ruicheng Wang, Sicheng Xu, Yue Dong, Yu Deng, Jianfeng Xiang, Zelong Lv, Guangzhong Sun, Xin Tong, and Jiaolong Yang.
\newblock Moge-2: Accurate monocular geometry with metric scale and sharp details.
\newblock In \emph{Advances in Neural Information Processing Systems}, pages 35928--35959. Curran Associates, Inc., 2025{\natexlab{c}}.

\bibitem[Wang et~al.(2026{\natexlab{b}})Wang, Meiner, Shubham, De~La~Parra, and Kumar]{httm}
Weitian Wang, Lukas Meiner, Rai Shubham, Cecilia De~La~Parra, and Akash Kumar.
\newblock Httm: Head-wise temporal token merging for faster vggt.
\newblock In \emph{Proceedings of the IEEE/CVF Conference on Computer Vision and Pattern Recognition (CVPR)}, pages 26379--26388, 2026{\natexlab{b}}.

\bibitem[Wang et~al.(2026{\natexlab{c}})Wang, Zhou, Zhu, Chang, Zhou, Li, Chen, Pang, Shen, and He]{pi3}
Yifan Wang, Jianjun Zhou, Haoyi Zhu, Wenzheng Chang, Yang Zhou, Zizun Li, Junyi Chen, Jiangmiao Pang, Chunhua Shen, and Tong He.
\newblock \textbackslash pi\^{}3: Permutation-equivariant visual geometry learning.
\newblock In \emph{International Conference on Learning Representations}, pages 10481--10497, 2026{\natexlab{c}}.

\bibitem[Wang and Xu(2026)]{flashvggt}
Zipeng Wang and Dan Xu.
\newblock {FlashVGGT: Efficient and Scalable Visual Geometry Transformers with Compressed Descriptor Attention}.
\newblock In \emph{Proceedings of the IEEE/CVF Conference on Computer Vision and Pattern Recognition (CVPR)}, 2026.

\bibitem[Wofk et~al.(2019)Wofk, Ma, Yang, Karaman, and Sze]{fastdepth}
Diana Wofk, Fangchang Ma, Tien-Ju Yang, Sertac Karaman, and Vivienne Sze.
\newblock {FastDepth: Fast Monocular Depth Estimation on Embedded Systems}.
\newblock In \emph{2019 International Conference on Robotics and Automation (ICRA)}, pages 6101--6108, 2019.

\bibitem[Wu et~al.(2025)Wu, Li, Zhou, Lin, Gao, Yan, ming Yin, Bai, Xu, Chen, Chen, Tang, Zhang, Wang, Yang, Yu, Cheng, Liu, Li, Zhang, Meng, Wei, Ni, Chen, Cao, Peng, Qu, Wu, Wang, Yu, Wen, Feng, Xu, Wang, Zhang, Zhu, Wu, Cai, and Liu]{wu2025qwenimagetechnicalreport}
Chenfei Wu, Jiahao Li, Jingren Zhou, Junyang Lin, Kaiyuan Gao, Kun Yan, Sheng ming Yin, Shuai Bai, Xiao Xu, Yilei Chen, Yuxiang Chen, Zecheng Tang, Zekai Zhang, Zhengyi Wang, An Yang, Bowen Yu, Chen Cheng, Dayiheng Liu, Deqing Li, Hang Zhang, Hao Meng, Hu Wei, Jingyuan Ni, Kai Chen, Kuan Cao, Liang Peng, Lin Qu, Minggang Wu, Peng Wang, Shuting Yu, Tingkun Wen, Wensen Feng, Xiaoxiao Xu, Yi Wang, Yichang Zhang, Yongqiang Zhu, Yujia Wu, Yuxuan Cai, and Zenan Liu.
\newblock Qwen-image technical report, 2025.

\bibitem[Wu et~al.(2026)Wu, Wang, and Yu]{metom}
Zhuojie Wu, Shijie Wang, and Xin Yu.
\newblock {MeToM: Metadata-Guided Token Merging for Efficient Video LLMs}.
\newblock In \emph{Proceedings of the IEEE/CVF Conference on Computer Vision and Pattern Recognition (CVPR)}, pages 10441--10450, 2026.

\bibitem[Xie et~al.(2026)Xie, Chen, Zhang, Hao, Ma, Li, and Fang]{saliencydriven}
Weiying Xie, Xiaoyu Chen, Xin Zhang, Chenhe Hao, Jitao Ma, Yunsong Li, and Leyuan Fang.
\newblock {Saliency-Driven Token Merging for Vision Transformers}.
\newblock In \emph{Proceedings of the IEEE/CVF Conference on Computer Vision and Pattern Recognition (CVPR)}, pages 32184--32193, 2026.

\bibitem[Xu et~al.(2025)Xu, Lin, Luo, Wang, Yao, Zhu, Pu, Chi, Sun, Wang, et~al.]{ppd}
Gangwei Xu, Haotong Lin, Hongcheng Luo, Xianqi Wang, Jingfeng Yao, Lianghui Zhu, Yuechuan Pu, Cheng Chi, Haiyang Sun, Bing Wang, et~al.
\newblock Pixel-perfect depth with semantics-prompted diffusion transformers.
\newblock \emph{arXiv preprint arXiv:2510.07316}, 2025.

\bibitem[Xu et~al.(2022)Xu, Zhang, Zhang, Sheng, Li, Dong, Zhang, Xu, and Sun]{evovit}
Yifan Xu, Zhijie Zhang, Mengdan Zhang, Kekai Sheng, Ke Li, Weiming Dong, Liqing Zhang, Changsheng Xu, and Xing Sun.
\newblock {Evo-ViT: Slow-Fast Token Evolution for Dynamic Vision Transformer}.
\newblock \emph{Proceedings of the AAAI Conference on Artificial Intelligence}, 36\penalty0 (3):\penalty0 2964--2972, 2022.

\bibitem[Yang et~al.(2025)Yang, Choi, Zinke, and Kang]{qsca}
Jincheol Yang, Jaemin Choi, Matti Zinke, and Suk-Ju Kang.
\newblock {QSCA: Quantization with Self-Compensating Auxiliary for Monocular Depth Estimation}.
\newblock In \emph{Advances in Neural Information Processing Systems}, pages 31444--31465. Curran Associates, Inc., 2025.

\bibitem[Yang et~al.(2024{\natexlab{a}})Yang, Kang, Huang, Xu, Feng, and Zhao]{yang2024depth}
Lihe Yang, Bingyi Kang, Zilong Huang, Xiaogang Xu, Jiashi Feng, and Hengshuang Zhao.
\newblock Depth anything: Unleashing the power of large-scale unlabeled data.
\newblock In \emph{2024 IEEE/CVF Conference on Computer Vision and Pattern Recognition (CVPR)}, pages 10371--10381. IEEE, 2024{\natexlab{a}}.

\bibitem[Yang et~al.(2024{\natexlab{b}})Yang, Kang, Huang, Zhao, Xu, Feng, and Zhao]{yang2024bdepth}
Lihe Yang, Bingyi Kang, Zilong Huang, Zhen Zhao, Xiaogang Xu, Jiashi Feng, and Hengshuang Zhao.
\newblock Depth anything v2.
\newblock \emph{Advances in neural information processing systems}, 37:\penalty0 21875--21911, 2024{\natexlab{b}}.

\bibitem[You et~al.(2026)You, Lyu, Lyu, Li, Zhao, Hu, Tang, and Guo]{regimevggt}
Jinhao You, Shuo Lyu, Zhuohang Lyu, Tanxuan Li, Zibo Zhao, Jiaxiang Hu, Kai Tang, and Yichen Guo.
\newblock {RegimeVGGT: Layer-Wise Spatially Preserving Redundancy Removal for Visual Geometry Grounded Transformer}, 2026.

\bibitem[Yuan et~al.(2024)Yuan, Liang, Ding, Liang, Zhang, and Hu]{expedit-dpt}
Yuhui Yuan, Weicong Liang, Henghui Ding, Zhanhao Liang, Chao Zhang, and Han Hu.
\newblock Expediting large-scale vision transformer for dense prediction without fine-tuning.
\newblock \emph{IEEE Transactions on Pattern Analysis and Machine Intelligence}, 46\penalty0 (1):\penalty0 250--266, 2024.

\bibitem[Zeng et~al.(2025)Zeng, Yu, Kong, and Tang]{tokentransforming}
Fanhu Zeng, Deli Yu, Zhenglun Kong, and Hao Tang.
\newblock {Token Transforming: A Unified and Training-Free Token Compression Framework for Vision Transformer Acceleration}, 2025.

\bibitem[Zeng et~al.(2022)Zeng, Jin, Liu, Qian, Luo, Ouyang, and Wang]{tcformer}
Wang Zeng, Sheng Jin, Wentao Liu, Chen Qian, Ping Luo, Wanli Ouyang, and Xiaogang Wang.
\newblock {Not All Tokens Are Equal: Human-Centric Visual Analysis via Token Clustering Transformer}.
\newblock In \emph{Proceedings of the IEEE/CVF Conference on Computer Vision and Pattern Recognition (CVPR)}, pages 11101--11111, 2022.

\bibitem[Zheng et~al.(2021)Zheng, Gao, Zhang, Li, Wang, Li, and Dong]{act}
Minghang Zheng, Peng Gao, Renrui Zhang, Kunchang Li, Xiaogang Wang, Hongsheng Li, and Hao Dong.
\newblock {End-to-End Object Detection with Adaptive Clustering Transformer}.
\newblock In \emph{British Machine Vision Conference (BMVC)}, 2021.

\bibitem[Zheng et~al.(2026)Zheng, Oechsle, Sandstr{\"o}m, Rakotosaona, Tombari, and Gilitschenski]{gotohunt}
Shuhong Zheng, Michael Oechsle, Erik Sandstr{\"o}m, Marie-Julie Rakotosaona, Federico Tombari, and Igor Gilitschenski.
\newblock {Good Token Hunting: A Hitchhiker's Guide to Token Selection for Visual Geometry Transformers}, 2026.

\end{thebibliography}
}

\clearpage
\setcounter{page}{1}
\maketitlesupplementary

\setcounter{section}{0}
\renewcommand{\thesection}{\Alph{section}}
\renewcommand{\theHsection}{supp.\Alph{section}}

\begin{figure*}
    \centering
    \includegraphics[width=\textwidth]{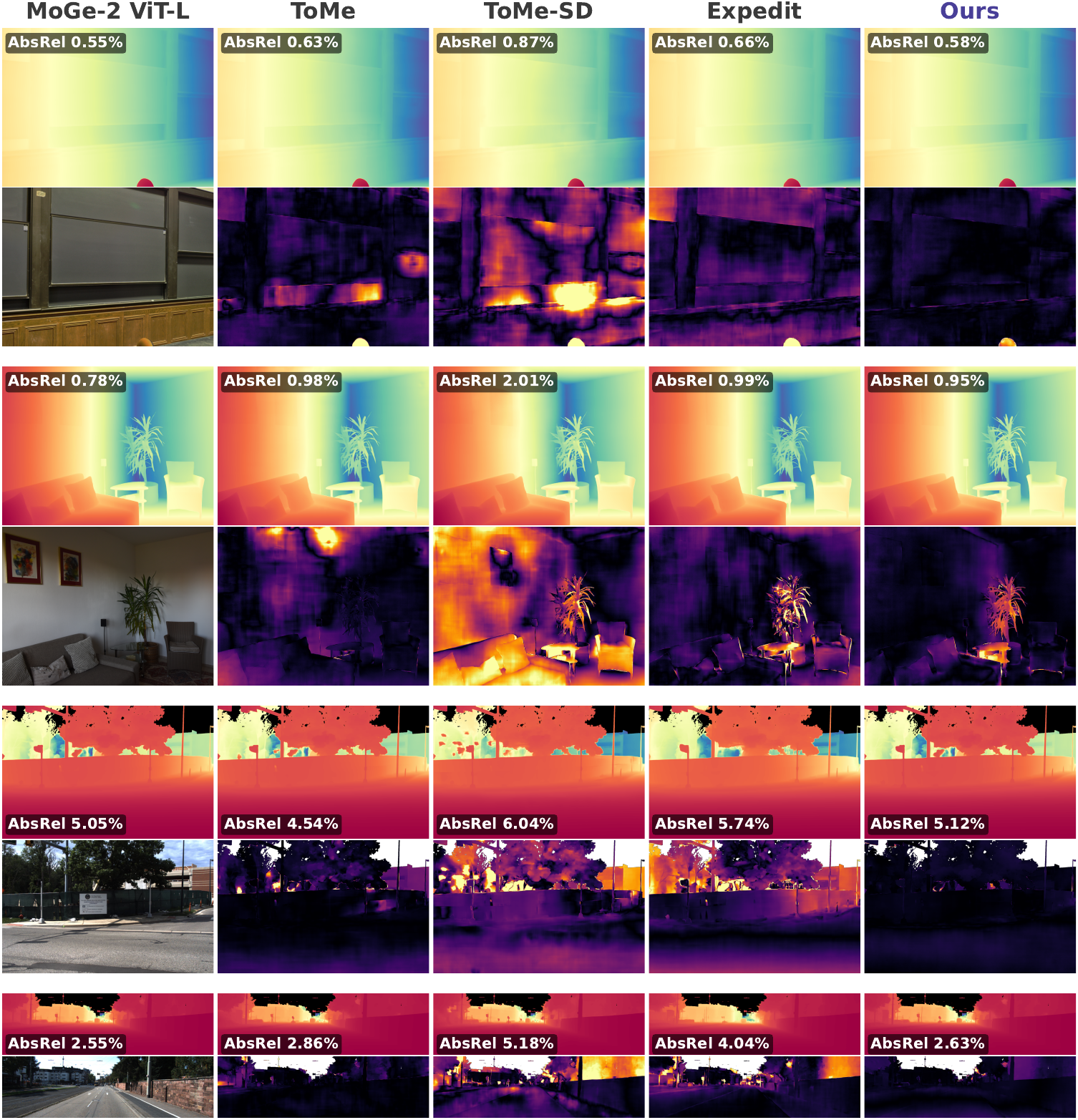}
    \caption{\textbf{Qualitative examples} comparing MoGe-2 Large with and 
    without token reduction. This is an enlarged version of 
    \cref{fig:qualitative-examples-moge2}.}
    \label{fig:qualitative-examples-moge2-full}
\end{figure*}

\begin{figure*}
    \centering
    \includegraphics[width=\textwidth]{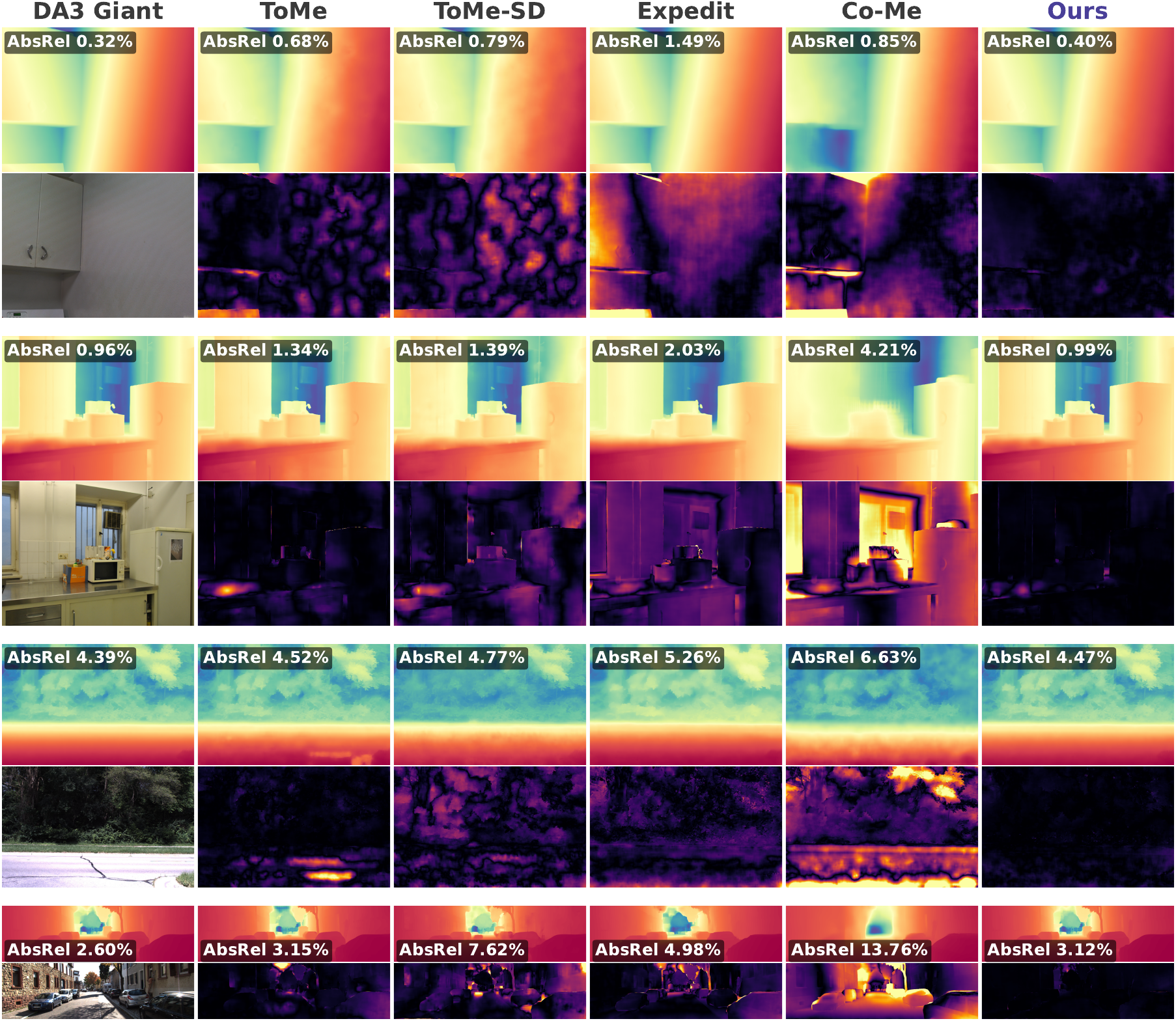}
    \caption{\textbf{Qualitative examples} comparing Depth Anything~3 Giant with and
    without token reduction. This is an enlarged version of \cref{fig:qualitative-examples-da3}.}
    \label{fig:qualitative-examples-da3-full}
\end{figure*}

We provide additional details and results to complete the explanation 
of the main paper. \Cref{sec:supp_patterns} elaborates on the token
reduction patterns, resulting distributions of reduced token and
inversely proportional computational budget. \Cref{sec:supp_classifier}
presents qualitative classification results for the trained token
classifier. \cref{fig:oracle-injection-points-large} extends 
\cref{fig:oracle-injection-points-small}, and presents results for
reduction based on pseudo-labels across a range of reduction points
$k$ for the remaining evaluation datasets. \cref{fig:examples-zetas}
show examples of how sparser token sampling patterns $\zeta > 1$
may impact quality near edges of planar surfaces. In addition,
we provide enlarged versions of the qualitative results in 
\cref{fig:qualitative-examples-moge2-full} and \cref{fig:qualitative-examples-da3-full}.

\begin{figure*}[!b]
    \centering
    \includegraphics[width=\textwidth]{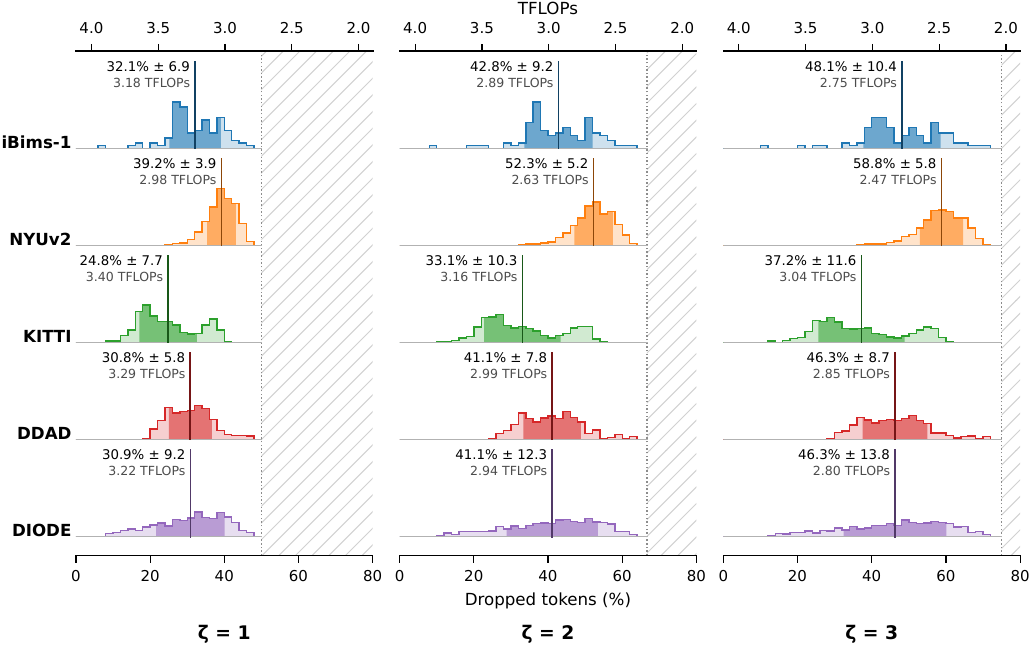}
    \captionof{figure}{\textbf{Dropped tokens and TFLOPs for different $\zeta$.} 
    Distribution of the fraction of dropped tokens per image on each evaluation dataset for 
    MoGe-2 Large, with $\zeta = 1, 2, 3$ from left to right. Vertical lines mark the mean, 
    annotated with the standard deviation and the average TFLOPs, while darker areas cover 
    one standard deviation around the mean. The top axis maps the fraction of dropped tokens 
    to the corresponding TFLOPs, and hatched areas lie beyond the maximum fraction of tokens 
    that can be dropped, $\zeta/(\zeta+1)$.
    }
    \label{fig:dropped-flops-z}
\end{figure*}

\section{Sampling Patterns and Dropped Tokens}
\label{sec:supp_patterns}

Within a skip region, tokens are reduced according to the regular 
pattern defined by \cref{eq:dropping-pattern}: a token at grid 
position $(i,j)$ is retained if $(i+j) \bmod (\zeta+1) = 0$.
Visualizations of the token reduction pattern is provided in 
\cref{fig:reduction-checker}. A fraction of $\zeta/(\zeta+1)$ 
of the \textit{skip} tokens is therefore reduced, \ie about 50\%, 
67\% and 75\% for $\zeta = 1, 2, 3$, respectively.
For $\zeta=1$, the pattern is a checkerboard, and every dropped token 
has four retained neighbors at distance one, so Eq.~\ref{eq:recovery} 
reduces to their mean. Larger values of $\zeta$ give sparser diagonal 
patterns, in which the closest retained token in a given direction 
can be up to $\zeta$ positions away. \textit{Keep} regions are not 
affected by $\zeta$ and retain all their tokens. Unlike the baselines, 
which reduce a fixed number of tokens, our approach drops tokens 
dynamically based on the amount of surfaces. This makes the number of 
dropped tokens highly dependent on the content of the image.
\cref{fig:dropped-flops-z} shows the distributions of the reduced
tokens across evaluation datasets for for MoGe-2 Large, $k=6$ and 
$\zeta \in \{1, 2, 3\}$. We first discuss the standard configuration 
($\zeta=1$). Since at most half of the tokens of a skip region are 
dropped, this fraction is bounded by 50\%, reached only if all tokens 
of an image are classified as \textit{skip}. On average, the fewest 
tokens are dropped on KITTI and the most on NYUv2, with 24.8\% and 39.2\%, 
respectively. The distributions also differ in shape: on NYUv2, the 
fraction of dropped tokens stays close to its mean, with a standard 
deviation of 3.9\%, whereas DIODE, which mixes indoor and outdoor 
scenes, has the widest distribution, with 9.2\%.

\newcommand{\framedgraphic}[1]{%
  {\setlength{\fboxsep}{0pt}%
   \fbox{\includegraphics[width=\dimexpr\linewidth-2\fboxrule\relax]{#1}}}%
}
  
\begin{figure}[t]
  \centering
  \begin{subfigure}[b]{0.3\columnwidth}
    \centering
    \framedgraphic{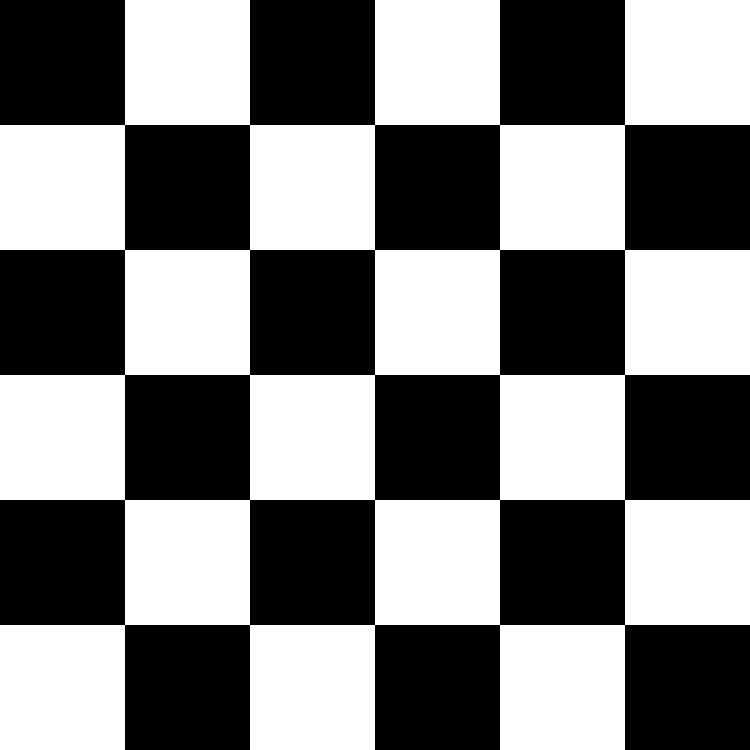}
    \caption{$\zeta = 1$}
    \label{fig:reduction-checker-wb}
  \end{subfigure}
  \hfill
  \begin{subfigure}[b]{0.3\columnwidth}
    \centering
    \framedgraphic{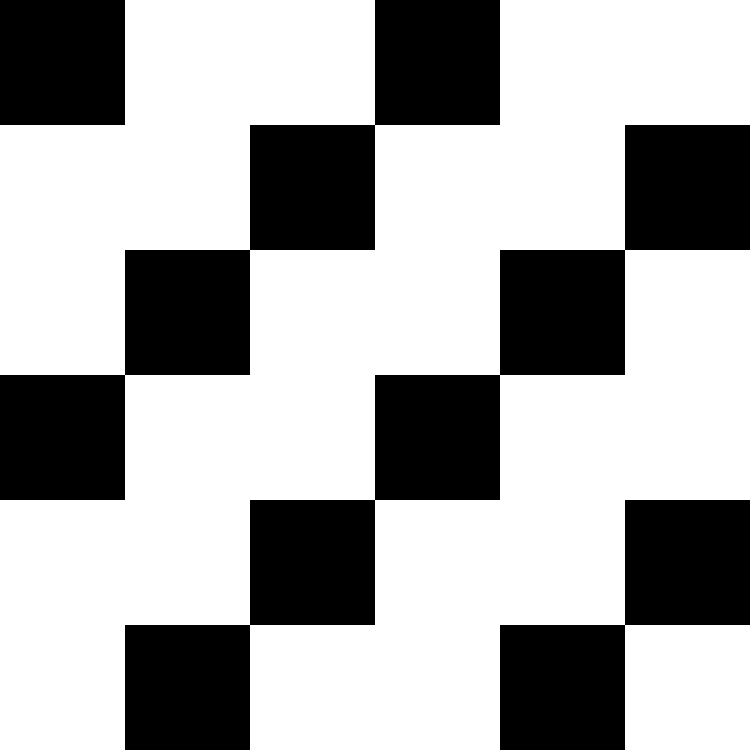}
    \caption{$\zeta = 2$}
    \label{fig:reduction-checker-wbb}
  \end{subfigure}
  \hfill
  \begin{subfigure}[b]{0.3\columnwidth}
    \centering
    \framedgraphic{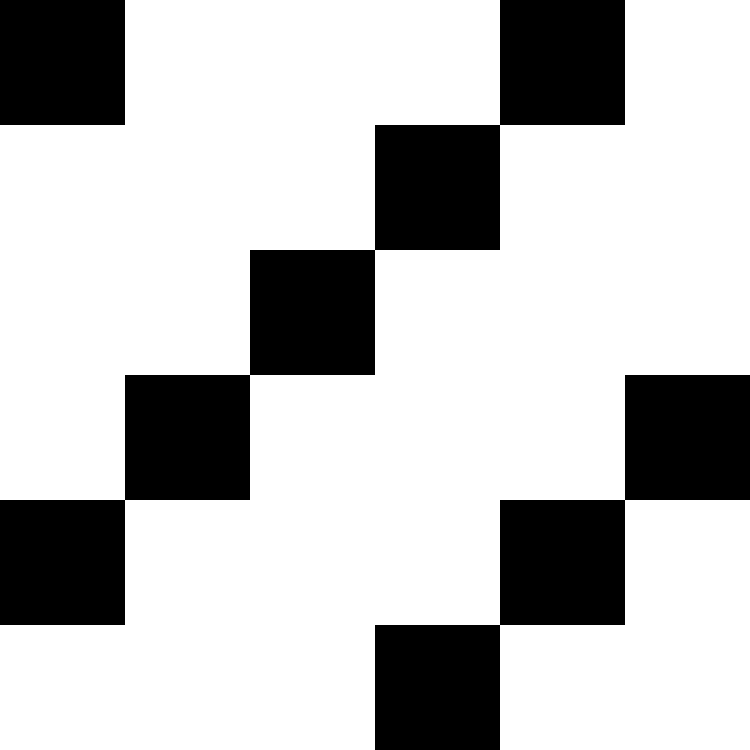}
    \caption{$\zeta = 3$}
    \label{fig:reduction-checker-wbbb}
  \end{subfigure}
  \caption{\textbf{Token sampling patterns.} Patterns applied within
  skip regions for $\zeta \in \{1, 2, 3\}$, following Eq.~\ref{eq:dropping-pattern}. 
  Black squares are retained tokens and white squares are dropped tokens. 
  Larger values of $\zeta$ give sparser patterns.}
  \label{fig:reduction-checker}
\end{figure}
\begin{table}
\centering
\caption{\textbf{Token classification performance.} Predictions of the classifier $C_\theta$ compared with the pseudo-labels of $G$ on the evaluation datasets, with skip as the positive class.}
\label{tab:classifier-performance}
\resizebox{\columnwidth}{!}{%
\begin{tabular}{l ccccc ccccc}
\toprule
& \multicolumn{5}{c}{MoGe-2 Large~\cite{moge2}} & \multicolumn{5}{c}{DA3 Giant~\cite{depthanything3}} \\
\cmidrule(lr){2-6} \cmidrule(lr){7-11}
Dataset
& Acc$\uparrow$ & Prec$\uparrow$ & Rec$\uparrow$ & F1$\uparrow$ & IoU$\uparrow$
& Acc$\uparrow$ & Prec$\uparrow$ & Rec$\uparrow$ & F1$\uparrow$ & IoU$\uparrow$\\
\midrule
DIODE~\cite{diode-dataset}    & 0.810 & 0.855 & 0.803 & 0.819 & 0.715 & 0.695 & 0.848 & 0.630 & 0.702 & 0.564 \\
KITTI~\cite{kitti-dataset}    & 0.730 & 0.713 & 0.743 & 0.716 & 0.562 & 0.788 & 0.703 & 0.808 & 0.743 & 0.595 \\
DDAD~\cite{ddad-dataset}      & 0.849 & 0.870 & 0.882 & 0.873 & 0.777 & 0.780 & 0.895 & 0.803 & 0.844 & 0.733 \\
iBims-1~\cite{ibims-dataset}  & 0.866 & 0.910 & 0.871 & 0.888 & 0.804 & 0.861 & 0.893 & 0.825 & 0.853 & 0.752 \\
NYUv2~\cite{nyuv2-dataset}    & 0.743 & 0.733 & 0.920 & 0.813 & 0.688 & 0.730 & 0.659 & 0.831 & 0.728 & 0.579 \\
\midrule
\midrule
\rowcolor{blue!8}Average      & 0.800 & 0.816 & 0.844 & 0.822 & 0.709 & 0.771 & 0.800 & 0.779 & 0.774 & 0.645 \\
\bottomrule
\end{tabular}%
}
\end{table}

\paragraph{Effect of $\zeta$.}
For the sparser patterns $\zeta \in \{2, 3\}$, the fraction of dropped 
tokens is bounded by 67\% and 75\%, respectively. The classifier and 
the reduction point do not depend on $\zeta$, so the skip regions of 
an image are the same for all patterns, and only the fraction of 
\textit{skip} tokens that is reduced changes. As a result, both the 
mean and the standard deviation of the dropped tokens scale with 
$\zeta/(\zeta+1)$, \eg from $39.2\%$ to $52.3\%$ and $58.8\%$ on NYUv2.

\paragraph{Computation.}
The top axis of \cref{fig:dropped-flops-z} shows the count of floating 
point operations corresponding to the amount of reduced tokens on the 
bottom axis. Each reduced token shrinks the computational cost of all 
subsequent ViT blocks, so the TFLOPs are inversely proportional to 
the fraction of dropped tokens. For $\zeta=1$, the average count of
floating point operations ranges between 2.98~TFLOPs on NYUv2 and 
3.40~TFLOPs on KITTI. While the model without token reduction requires
up 4.21~TFLOPs (see \cref{tab:main-table}). The per-dataset 
averages define the computation budget to which the baselines are 
matched in \cref{tab:main-speedup} and \cref{fig:performance-inference}.
Sparser patterns therefore reduce the computation further, but each 
step gains less, since the dropped fraction of a skip region grows 
from 50\% to 67\% and only then to 75\%. On NYUv2, the computation 
decreases from 2.98 to 2.63 and 2.47~TFLOPs, while the AbsRel increases 
from 3.948 to 4.571 and 6.912 (see \cref{tab:main-table}).

\section{Token Classification Performance}
\label{sec:supp_classifier}
The classifier $C_\theta$ is trained to mimic the pseudo-labels of the 
geometry model $G$ from the tokens of the target model at the reduction
point $k$ (\cref{sec:token-classifier}). To evaluate this, we compare 
the classifiers predictions $m_{ij}$ with the pseudo-labels $y_{ij}$ 
on the five evaluation datasets, none of which is used for training. 
\Cref{tab:classifier-performance} reports accuracy, precision, recall, 
F1 score and IoU, with \textit{skip} as the positive class, for MoGe-2 
Large~\cite{moge2} and Depth Anything 3 Giant~\cite{depthanything3} 
as target models. In both cases, $G$ is MoGe-2 Large and the classifier 
is attached after block $k=6$. The classifier reaches an average F1 
score of 0.822 and 0.774 for MoGe-2 and Depth Anything 3, respectively.
For both models, the agreement with the pseudo-labels is highest on 
iBims-1, with F1 scores of 0.888 and 0.853. The lowest F1 score is 
obtained on KITTI for MoGe-2 (0.716) and on DIODE for Depth Anything 3 
(0.702). On NYUv2, the recall of the MoGe-2 classifier (0.920) is considerably 
higher than its precision (0.733), implying that the classifier has the 
tendency of marking tokens as skip even when they should not be skipped.
For MoGe-2, NYUv2 is also the dataset with the largest increase in AbsRel 
when replacing the pseudo-labels with the classifier in \cref{tab:pseudolabels-vs-classifier} (from 3.769 to 3.947). Since the classifier marks more tokens as skip 
than the pseudo-labels, more tokens are dropped, which is consistent 
with the lower accuracy and with the lowest computation among all 
datasets in Tab.~1 (2.98~TFLOPs).

\section{LLM Usage Statement}
\begin{figure*}[t]
  \centering
  \begin{subfigure}[b]{0.48\textwidth}
    \centering
    \includegraphics[width=\linewidth]{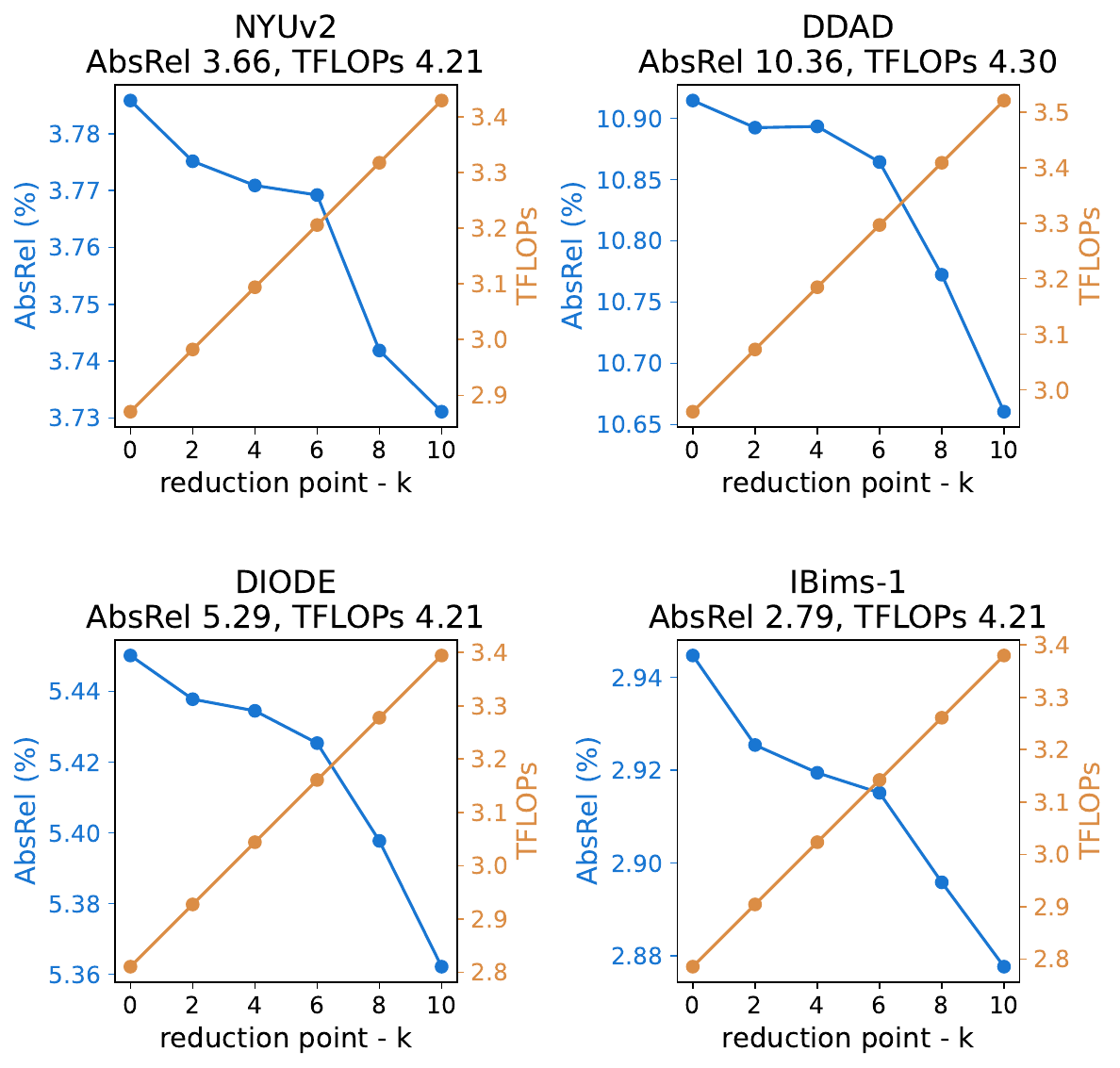}
    \caption{MoGe-2 Large}
    \label{fig:oracle-injection-points-large-moge2}
  \end{subfigure}
  \hfill
  \begin{subfigure}[b]{0.48\textwidth}
    \centering
    \includegraphics[width=\linewidth]{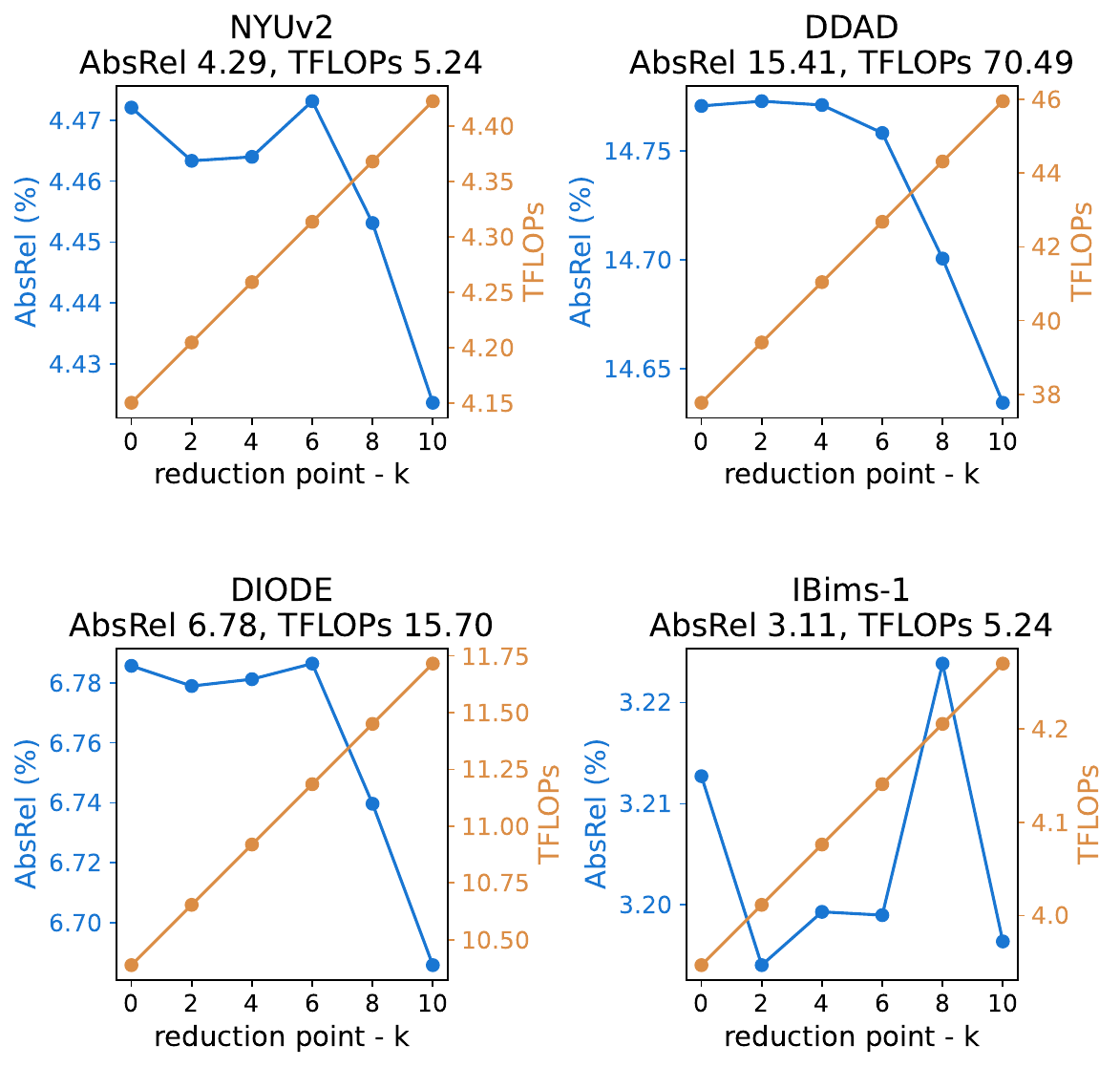}
    \caption{Depth Anything 3 Giant}
    \label{fig:oracle-injection-points-large-da3}
  \end{subfigure}
  \caption{
  \textbf{Reduction point $k$.} This is an extension of 
  Fig.~\ref{fig:oracle-injection-points-small} presenting results
  for MoGe-2~\cite{moge2} and Depth Anything~3~\cite{depthanything3}
  evaluated on the remaining datasets for a range of reduction points 
  and token reduction based on pseudo-labels. AbsRel and FLOPs values
  above the plots are for the model without token reduction.
  }
  \label{fig:oracle-injection-points-large}
\end{figure*}

Claude by Anthropic was used to correct grammar and typos in the
authors' manuscript and to prototype \cref{fig:overview}, which was
subsequently edited by the authors. Claude Code was used to implement
parts of our method, following the authors' instructions. The
generated code was reviewed, edited and tested by the authors.
Additionally, Claude Code was used to edit the style of the following
figures: \ref{fig:mainteaser}, \ref{fig:comparing-merging},
\ref{fig:performance-inference}, \ref{fig:flops-vs-absrel-sizes},
\ref{fig:oracle-injection-points-small}, \ref{fig:dropped-flops-z},
and \ref{fig:oracle-injection-points-large}.


\end{document}